\documentclass{article}

\usepackage{microtype}
\usepackage{graphicx}
\usepackage{subcaption}
\usepackage{booktabs} 

\usepackage{hyperref}

\usepackage{multirow}
\usepackage{colortbl}
\usepackage[table]{xcolor}

\definecolor{cpdrow}{RGB}{232,239,252}
\definecolor{nagray}{gray}{0.95}
\definecolor{gainred}{RGB}{204,0,0}
\providecommand{\rightedgecolor}[2]{\multicolumn{1}{>{\columncolor{#1}[\tabcolsep][0pt]}c@{}}{#2}}
\providecommand{\leftedgecolor}[2]{\multicolumn{1}{@{}>{\columncolor{#1}[0pt][\tabcolsep]}l}{#2}}
\providecommand{\gain}[1]{\,{\scriptsize\textbf{{\textcolor{gainred}{$+#1\%$}}}}}

\usepackage[preprint]{icml2027}

\usepackage{amsmath}
\usepackage{amssymb}
\usepackage{mathtools}
\usepackage{amsthm}
\usepackage[dvipsnames]{xcolor}

\usepackage[capitalize,noabbrev]{cleveref}

\theoremstyle{plain}
\newtheorem{theorem}{Theorem}[section]
\newtheorem{proposition}[theorem]{Proposition}
\newtheorem{lemma}[theorem]{Lemma}

\theoremstyle{definition}
\newtheorem{definition}[theorem]{Definition}

\theoremstyle{remark}

\usepackage[textsize=tiny]{todonotes}

\icmltitlerunning{Coherent Parallel Drafting for Speculative Decoding in Looped Language Models}

\begin{document}

\twocolumn[
  \icmltitle{Coherent Parallel Drafting for Speculative Decoding \\ in Looped Language Models}



  \icmlsetsymbol{equal}{*}

  \begin{icmlauthorlist}
    \icmlauthor{Tianyi Zhao}{yyy}
    \icmlauthor{Chen Chen}{yyy}
  \end{icmlauthorlist}

  \icmlaffiliation{yyy}{Department of Computer Science, University of Virginia, Charlottesville, USA}

  \icmlcorrespondingauthor{Tianyi Zhao}{abs4dj@virginia.edu}

  \icmlkeywords{Machine Learning, ICML}

  \vskip 0.3in
]



\printAffiliationsAndNotice{}  

\begin{abstract}
Recurrent parallel drafting leverages the multi-token
predictive capabilities of looped language models, yet its effectiveness deteriorates substantially under stochastic sampling.
We identify refinement--sampling mismatch as a structural source of this inefficiency, whereby independently sampled drafts may diverge from the trajectory along which recurrent computation has accumulated.
Our analysis reveals trajectory coherence as a critical link between predictive fidelity and decoding efficiency.
Motivated by this insight, we introduce \textbf{C}oherent \textbf{P}arallel \textbf{D}rafting (\textbf{CPD}), which integrates
coupled stochastic refinement into the native latent computation of looped models.
We establish lossless decoding with stateful recurrent proposals under both token-level and block-level verification for arbitrary fixed refinement budgets.
Extensive experiments demonstrate that CPD improves the utilization of recurrent computation and recovers a substantial portion of the greedy--sampling gap, without additional training or model forward passes\footnote{Our code is available at \url{https://github.com/Aliciaa-svg/coherent_parallel_drafting}}.
\end{abstract}

\section{Introduction}
\begin{figure*}[ht]
  \begin{center}
\centerline{\includegraphics[width=0.95\textwidth]{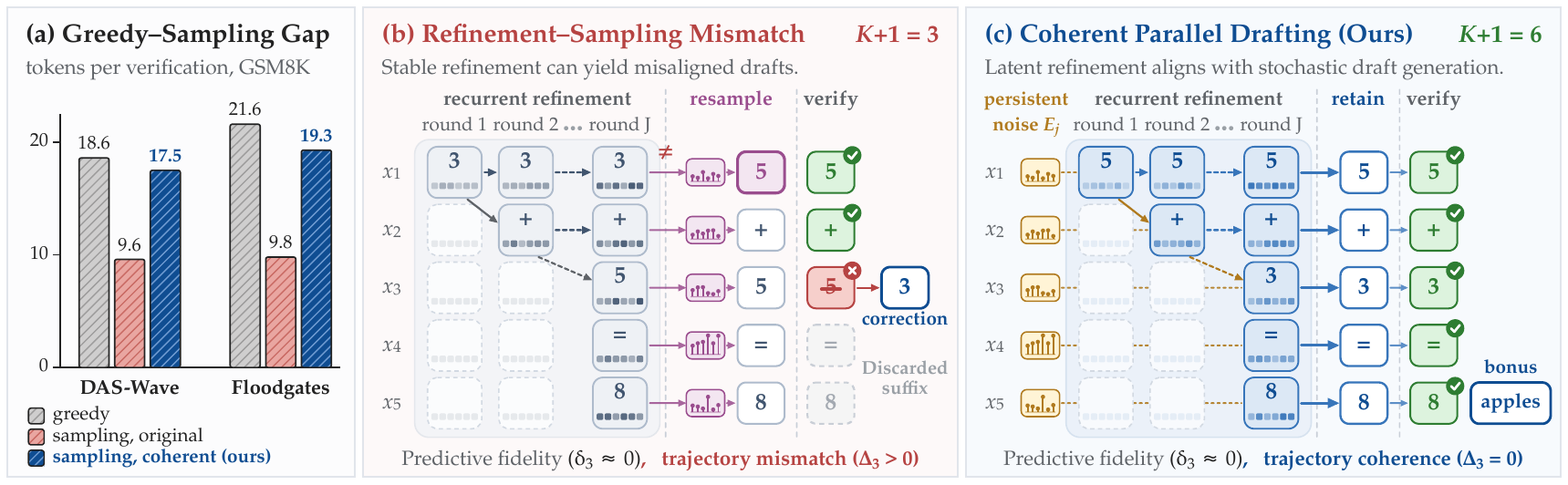}}
    \caption{\textbf{Trajectory coherence links recurrent predictive capacity to decoding efficiency.}
    \textbf{(a)}~Independent resampling nearly halves the tokens committed  per verification, while coherent refinement recovers much of this gap (GSM8K, Recurrent Llama~3.2, matched refinement budgets).
\textbf{(b,c)}~Cells show tokens and their latent states.
Horizontal and diagonal arrows denote latent-state updates and token feedback, respectively; stem plots represent identical noise realizations across the two panels.
\textbf{(b)}~Despite stable refinement along $\mathtt{3 + 5 = 8}$, independent resampling yields $\mathtt{5 + 5 = 8}$, misaligning the sampled trajectory with the refined predictions.
\textbf{(c)}~Coherent refinement couples stochastic token feedback with latent-state evolution, preserving the refined trajectory $\mathtt{5 + 3 = 8}$ through draft generation. $\delta_3$ and $\Delta_3$ quantify conditional prediction error
and prefix-induced discrepancy, respectively (Eq.~\eqref{eq:tv-decomposition}).
$K+1$ denotes the number of committed tokens, where $K$ is
the accepted draft length.
Prompt: ``{Tom has 3 apples and buys 5 more. 
How many apples does he have? A:}'';
verification outcomes are illustrative.}
    \label{fig:teaser}
  \end{center}
\end{figure*}

Looped language models have emerged as a promising paradigm for scaling reasoning capabilities without proportionally increasing model size~\cite{dehghani2018universal,giannou2023looped,geiping2025scaling,zhu2025scaling}.
By recurrently applying a shared stack of Transformer blocks, they decouple computational depth from parameter count, enabling additional test-time computation through iterative latent refinement.
However, parameter efficiency does not necessarily translate into inference efficiency: autoregressive generation requires repeated execution of the recurrent blocks for each token, incurring substantial inference latency~\cite{geiping2026efficient,cho2026loopspec}.

The recurrent architecture itself offers a natural avenue for alleviating this bottleneck. Intermediate recurrent states can yield informative token predictions without requiring full-depth computation, making looped language models particularly amenable to self-speculative decoding.
Recent advances exploit this property either by pipelining recurrent computation across token positions~\cite{cho2026loopspec,liu2026loopahead,zhu2026loopfill,xiao2026loopskim,ha2026wavefront} or parallel refinement of multiple future tokens~\cite{li2026shallow,suleymanzade2026looped}. The latter harnesses the recurrent architecture for multi-token prediction, amortizing the cost of full-depth verification across multiple generated tokens.

Despite this progress, the efficiency gains afforded by recurrent parallel refinement do not readily carry over from greedy decoding to stochastic sampling~\cite{suleymanzade2026looped}.
As shown in Figure~\ref{fig:teaser}(a), switching to stochastic
sampling roughly halves the number of tokens committed per
verification for both DAS-Wave~\cite{li2026shallow} and Floodgates~\cite{suleymanzade2026looped}
under matched refinement budgets.
Yet reduced acceptance under stochastic verification does not necessarily imply an intrinsic limitation of stochastic generation.
This observation raises a fundamental question: \emph{to what extent is this greedy--sampling gap inherent to stochastic generation, and to what extent does it arise from the drafting procedure itself?}

Our analysis reveals a structural source of avoidable inefficiency, which we term \textbf{refinement--sampling mismatch}.
Recurrent parallel drafting couples iterative latent refinement along the depth dimension with the propagation of token feedback along the sequence dimension.
However, in existing parallel drafting methods for looped models, stochastic sampling is decoupled from recurrent refinement: the latter evolves along a deterministic trajectory induced by greedy token feedback, whereas the final drafts are sampled independently from the resulting proposal distributions.
This decoupling gives rise to {incoherent refinement}, whereby the sampled trajectory may deviate from the one along which recurrent computation has accumulated (Figure~\ref{fig:teaser}(b)).
Crucially, this mismatch can persist even after the refined trajectory has stabilized and conditional prediction errors have vanished.
This reveals a limitation beyond refinement instability: the predictive gains from recurrent computation need not translate into decoding efficiency when refinement and draft generation follow different trajectories.
%

Motivated by this principle, we introduce \textbf{Coherent Parallel Drafting (CPD)}, a training-free drafting framework for lossless speculative decoding that aligns the native recurrent computation of looped models with stochastic draft generation.
Building on coupled sampling~\citep{so2026speculative,wang2026xpress}, CPD integrates stochastic token selection into the evolution of carried latent states, retaining the final-round samples and their associated proposals for verification (Figure~\ref{fig:teaser}(c)).
The original greedy refinement procedure emerges naturally as its constant-noise special case.
%
The final-round samples and their associated proposal distributions are used directly for verification without resampling.
To establish distributional exactness in the presence of evolving recurrent states, 
we further formalize {noise causality}, a structural condition that restricts each proposal distribution's dependence on sampling noise to preceding positions.
We prove that this condition ensures lossless generation under both token-level and block-level verification for arbitrary fixed refinement budgets, irrespective of whether the draft trajectory or latent states have converged.

Our empirical findings demonstrate that coherent refinement
recovers a substantial portion of the greedy--sampling gap
without increasing the refinement budget.
The consistent performance gains
highlight the complementary roles of predictive fidelity and
trajectory coherence in harnessing the multi-token predictive potential of looped language models.
In summary, our contributions are:
\begin{itemize}
    \item \textbf{Understanding.}
    We identify refinement--sampling mismatch as a structural source of inefficiency in recurrent parallel drafting, demonstrating that predictive fidelity and refinement stability alone are insufficient for effective stochastic drafting.

    \item \textbf{Method and Theory.}
    We introduce Coherent Parallel Drafting (CPD), which integrates coupled stochastic refinement into native recurrent latent computation without additional training.
    We characterize noise causality and establish lossless speculative decoding with stateful recurrent proposals under both token-level and block-level verification.

    \item \textbf{Empirical Results.}
    We demonstrate that trajectory coherence enables recurrent computation and increased predictive capacity to translate more effectively into decoding efficiency, yielding consistent acceleration across looped language models and sampling regimes.
\end{itemize}

\section{Preliminaries}
\label{sec:prelim}

\paragraph{Looped language models.}
Looped models perform iterative latent computation
by repeatedly applying a shared stack of Transformer blocks.
We adopt the recurrent-depth formulation
of~\citet{geiping2025scaling,mcleish2026teaching},
in which a prelude $\mathcal{P}$ encodes input tokens,
a shared recurrent core $\mathcal{R}$ progressively
refines latent representations, and a coda $\mathcal{C}$
maps the resulting states to output logits.
Given a token prefix $x_{\leq t}$ and recurrent depth $R$,
the model computes
\begin{equation}
\label{eq:looped}
\begin{aligned}
&s_{\leq t}^{(r)}
=
\mathcal{R}\big(
    \mathcal{P}(x_{\leq t}),
    s_{\leq t}^{(r-1)}
\big),
\quad r=1,\ldots,R,\\
&p(\cdot\mid x_{\leq t})
=
\Pi\big(\mathcal{C}(s_{\leq t}^{(R)})_t\big),
\end{aligned}
\end{equation}
where $\Pi$ denotes the decoding transformation from logits
to token probabilities, including temperature scaling and
top-$p$ truncation.
For models with random latent initialization, we write
$s_{\leq t}^{(0)}=N_{\leq t}$ and condition on a fixed
realization of $N$ throughout our analysis.
All three modules are causal along the
sequence dimension.
Importantly, intermediate recurrent states can also be
decoded into token predictions, providing a natural basis
for self-speculative decoding.

\paragraph{Speculative decoding.}
Speculative decoding amortizes target model evaluation across
multiple tokens~\citep{leviathan2023fast,chen2023accelerating}.
Given a committed prefix $c=x_{\leq L}$, a drafter proposes
$W$ candidate tokens $d_{1:W}$, and a single target evaluation
computes the corresponding conditional distributions. In the
standard setting,
\begin{equation}
\label{eq:proposal}
\begin{aligned}
\hat{q}_j(v)&=\Pr(d_j=v\mid c,d_{<j}),\\
p_j&=p(\cdot\mid c,d_{<j}),
\end{aligned}
\end{equation}
where $\hat{q}_j$ and $p_j$ denote the proposal and target
distributions, respectively.
Token-level verification sequentially accepts $d_j$ with
probability $\alpha_j$ until the first rejection, upon which
a correction is sampled from $\rho_j$, where
\begin{equation}
\label{eq:acceptance}
\begin{aligned}
\alpha_j&=\min\left\{1,\frac{p_j(d_j)}{\hat{q}_j(d_j)}\right\},\\
\rho_j&=\frac{(p_j-\hat{q}_j)_+}
{\|(p_j-\hat{q}_j)_+\|_1}.
\end{aligned}
\end{equation}
If all drafts are accepted, a bonus token is sampled from
$p_{W+1}$. Block-level verification~\citep{sun2025block}
instead selects an accepted prefix jointly.
Both mechanisms preserve the target distribution under
Eq.~\eqref{eq:proposal}.
Letting $K$ denote the accepted prefix length, each
verification commits $\tau=K+1$ tokens, ignoring sequence
termination.

\paragraph{Recurrent parallel refinement.}
Recent approaches to self-speculative decoding in looped language
models couple depth-wise latent refinement with position-wise token
feedback to predict multiple future tokens in parallel
\citep{li2026shallow,suleymanzade2026looped}.
Given a committed prefix $c=x_{\leq L}$, let
$u^{(e)}=(u_0^{(e)},\ldots,u_W^{(e)})$ denote the input window
at refinement round $e$, with $u_0^{(e)}=x_L$ as the fixed anchor,
and $s^{(e)}$ the updated latent states.
The refinement procedure is formulated as
\begin{equation}
\label{eq:refine}
\begin{aligned}
(u^{(1)},s^{(0)})
    &=\textsc{Init}(c),\\
(s^{(e)},q^{(e)})
    &=\textsc{Refine}_e(u^{(e)},s^{(e-1)}),\\
u_j^{(e+1)}
    &=\arg\max_{v\in\mathcal{V}}q_j^{(e)}(v),
    \qquad e<J,
\end{aligned}
\end{equation}
where $\textsc{Init}$ initializes the draft window,
$\textsc{Refine}_e$ advances the carried latent states in parallel
under a prescribed recurrent schedule, and $q_j^{(e)}$ denotes
the proposal distribution for draft position $j$, read out from
slot $j-1$ ($j=1,\ldots,W$).

\section{Understanding the Greedy--Sampling Gap}
\label{sec:understanding}
Recurrent parallel refinement constructs draft blocks through
iterative updates rather than sequential token generation.
When refinement and final draft generation are decoupled,
accurate predictions along the refined trajectory need not
translate into effective proposals for verification.
We formalize this distinction to understand the origin of
the greedy--sampling gap.

\subsection{Refinement--Sampling Mismatch}
\label{sec:mismatch}
\begin{figure}[t]
\centering
\includegraphics[width=0.9\columnwidth]{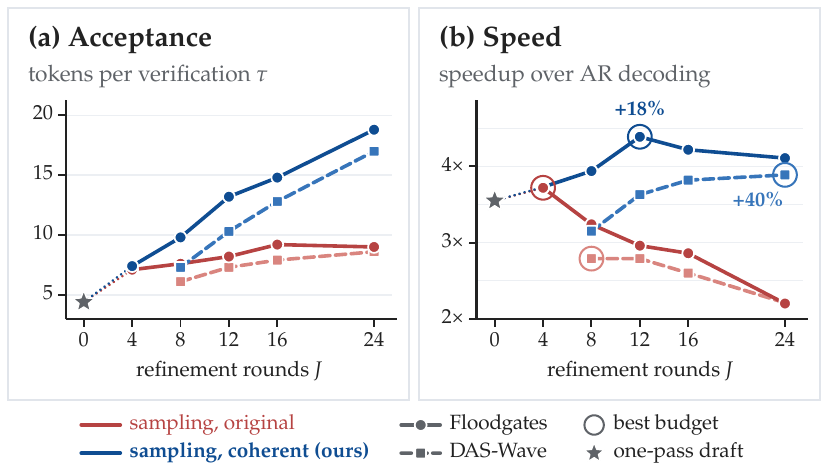}
\caption{\textbf{Coherent refinement converts additional recurrent
computation into effective multi-token prediction}.
(a) Tokens committed per verification and (b) decoding
    speedup relative to autoregressive sampling (GSM8K, first 100 problems).}
\label{fig:rounds}
\end{figure}

The effectiveness of parallel drafting is governed by prefix
survival rather than isolated token predictions.
For valid causal proposals, token-level verification induces
a conditional rejection probability
\begin{equation}
    \varepsilon_j =
    \mathbb{E}\left[
        \mathrm{TV}(p_j,\hat{q}_j)\mid K\geq j-1
    \right],
\end{equation}
where $K$ denotes the accepted prefix length.
By the chain rule for prefix survival,
\begin{equation}
\label{eq:acceptance-length}
    \mathbb{E}[\tau]
    =1+\sum_{\ell=1}^{W}
        \prod_{j=1}^{\ell}(1-\varepsilon_j).
\end{equation}
Early proposal discrepancies thus compromise the utility
of computation across the entire subsequent draft suffix.

In recurrent parallel refinement, proposals are constructed
along the refined trajectory $U=u_{1:W}^{(J)}$ but verified
along the sampled trajectory $D=d_{1:W}$.
To characterize this discrepancy, we define the target
conditional along the refined trajectory:
\begin{equation}
\label{eq:trajectory-targets}
    p_j^U = p(\cdot\mid x_{\leq L},U_{<j}).
\end{equation}
Let $\delta_j$ denote the conditional prediction error along
the refined trajectory and $\Delta_j$ the discrepancy induced
by the change in conditioning prefix:
\begin{equation}
\label{eq:tv-decomposition}
\begin{aligned}
    \delta_j &= \mathrm{TV}(p_j^U,\hat{q}_j),\\
    \Delta_j &= \mathrm{TV}(p_j,p_j^U),\\
    |\delta_j-\Delta_j|
    &\leq \mathrm{TV}(p_j,\hat{q}_j)
    \leq \delta_j+\Delta_j.
\end{aligned}
\end{equation}
This characterization exposes two complementary dimensions
of drafting effectiveness: \textbf{predictive fidelity} and
\textbf{trajectory coherence}.
In particular, even as $\delta_j$ vanishes, the verification
discrepancy approaches $\Delta_j$.

We quantify trajectory coherence by the common prefix length
between the refined and proposed trajectories:
\begin{equation}
\label{eq:coherence}
    L_{\mathrm{coh}}
    =\max\{\ell\in\{0,\ldots,W\}:
    U_{1:\ell}=D_{1:\ell}\}.
\end{equation}
While $\Delta_j=0$ whenever $j-1\leq L_{\mathrm{coh}}$,
independent final resampling induces a multiplicative decay
in prefix coherence, extending the collision-probability perspective of~\citet{so2026speculative} to refined-prefix survival.
Conditional on the refinement trace
$\mathcal{T}$,
\begin{equation}
\label{eq:coherence-survival}
    \Pr(L_{\mathrm{coh}}\geq\ell\mid\mathcal{T})
    =\prod_{j=1}^{\ell}\hat{q}_j(U_j).
\end{equation}
Crucially, refinement--sampling mismatch can arise even in the absence of inter-round instability.
Convergence does not imply concentration of the predictive distributions; additional recurrent computation may therefore improve predictive fidelity without resolving refinement--sampling mismatch.

\subsection{The Limits of Predictive Fidelity}

To isolate the effect of trajectory incoherence, we consider
an idealized setting in which conditional prediction errors
vanish. Let the target sample its first token uniformly from
$m$ symbols and deterministically repeat it thereafter:
\begin{equation}
\label{eq:toy-target}
\begin{aligned}
    p(v\mid x_{\leq L})&=1/m,\quad v\in\mathcal{V},\\
    p(v\mid x_{\leq L},z_{<j})
    &=\mathbf{1}\{v=z_1\},\quad j>1.
\end{aligned}
\end{equation}
where $|\mathcal{V}|=m$, and assume exact conditional
prediction along any refinement trajectory.
\begin{proposition}
\label{prop:toy}
Under token-level verification, for a draft window of
$W\geq2$, converged greedy decoding and fully coherent
sampling attain
\begin{equation}
    \tau_{\mathrm{greedy}}=\tau_{\mathrm{coh}}=W+1,
\end{equation}
whereas greedy refinement followed by independent resampling
yields
\begin{equation}
    \mathbb{E}[\tau_{\mathrm{ind}}]
    =2+\frac{W-1}{m}.
\end{equation}
\end{proposition}

A single stochastic choice can reduce the asymptotic
committed length to a fraction $1/m$ of that attainable
under coherent refinement, despite exact conditional prediction
and converged refinement.
The inefficiency cannot be resolved by additional
refinement alone, as the mismatch is introduced only after
recurrent computation has concluded.

\subsection{Trajectory Coherence in Recurrent Drafting}
\label{sec:diagnosis}

We investigate the practical implications of trajectory coherence
through controlled analyses of DAS-Wave and Floodgates on
Recurrent Llama~3.2 ($R=32$), using their default configurations
($W=32$, $J=24$, $k=1$).
For stochastic decoding, we use temperature~1 and top-$p$~0.7.
Our analysis focuses on how coherence mediates the benefits
of recurrent computation and predictive fidelity.

\textbf{Utility of recurrent computation.}
Figure~\ref{fig:rounds} reveals a pronounced disparity in the
returns from additional recurrent computation.
Increasing the refinement budget of Floodgates from 4 to
24 rounds improves the committed length only marginally
under independent resampling (7.1 to 9.0 tokens), but
substantially under coherent refinement
(7.4 to 18.8 tokens; Section~\ref{sec:method}).
The corresponding speedup curves further demonstrate that
coherence shifts the trade-off between refinement cost and
decoding efficiency.
These observations suggest that the limited returns from
recurrence under stochastic sampling stem in part from
trajectory incoherence rather than insufficient computation.

\textbf{Utility of predictive fidelity.}
Trajectory incoherence can obscure the advantages of stronger
drafters.
At $J=24$, coherent refinement widens the advantage of
Floodgates over DAS-Wave from 0.4 to 1.8 committed tokens
per verification (Figure~\ref{fig:rounds}).
This observation highlights the complementarity between
predictive fidelity and trajectory coherence in recurrent
parallel drafting.

Together, these findings motivate coherent refinement as a principle
for harnessing the multi-token predictive potential of
looped language models.

\section{Method}
\label{sec:method}

\begin{algorithm}[t]
\caption{$\mathtt{{Coherent}\,\, {P}arallel\,\, {D}rafting}$.}
\label{alg:cpd}
\begin{algorithmic}[1]
\REQUIRE Prefix $c$, window size $W$, refinement budget $J$,
         drafter $(\textsc{Init},\textsc{Refine})$
\ENSURE Drafts $d_{1:W}$ and proposals $\hat{q}_{1:W}$
\STATE $(u^{(1)},s^{(0)})\gets\textsc{Init}(c)$
\STATE \textcolor{MidnightBlue}{${E_1,\ldots,E_W
       \overset{\mathrm{i.i.d.}}{\sim}
       \operatorname{Exp}(1)^{\mathcal{V}}}$}
\FOR{$e=1,\ldots,J$}
    \STATE $(s^{(e)},q^{(e)})\gets
    \textsc{Refine}_e(u^{(e)},s^{(e-1)})$
    \STATE $u_j^{(e+1)}\gets
    \textcolor{MidnightBlue}{\mathcal{A}(q_j^{(e)},E_j)}$
    \hfill $j=1,\ldots,W$
\ENDFOR
\STATE \textbf{return}
       \textcolor{MidnightBlue}{$d_{1:W}=u_{1:W}^{(J+1)}$},
       $\hat{q}_{1:W}=q_{1:W}^{(J)}$
\end{algorithmic}
\end{algorithm}

\subsection{Coherent Parallel Drafting}
\label{sec:cpd}

CPD aligns recurrent computation with draft generation by
coupling latent state evolution with token selection, while
preserving the initialization and computational schedule of
the underlying drafter.

\textbf{A unified formulation of token selection.}
We express categorical sampling as a deterministic function
of exogenous randomness through an exponential race:
\begin{equation}
\label{eq:race}
    \mathcal{A}(q,E)=\arg\max_{v\in\mathcal{V}}
\frac{q(v)}{E(v)},
\end{equation}
where $E(v)\overset{\mathrm{i.i.d.}}{\sim}
\operatorname{Exp}(1)$.
For $E$ independent of $q$, $\mathcal{A}(q,E)\mid q\sim q$,
while $E\equiv\mathbf{1}$ recovers greedy selection.
Given fixed position-specific noise, autoregressive decoding
admits a triangular formulation:
\begin{equation}
\label{eq:triangular}
    z_j=\mathcal{A}(p(\cdot\mid c,z_{<j}),E_j),
    \qquad j=1,\ldots,W.
\end{equation}
This system uniquely determines a continuation under
fixed tie-breaking, with greedy decoding as its constant-noise
instance.
Existing recurrent parallel drafters refine a deterministic
trajectory induced by greedy feedback, yet generate the final
drafts under independently drawn sampling noise.

\textbf{Persistent-noise refinement.}
To couple stochastic token feedback with recurrent latent state evolution, CPD adopts a persistent-noise formulation~\citep{so2026speculative,wang2026xpress},
drawing independent position-specific noise vectors once per draft block and reusing them throughout refinement:
\begin{equation}
\label{eq:persistent-noise}
    E_j(v)\overset{\mathrm{i.i.d.}}{\sim}
    \operatorname{Exp}(1),
    \quad j=1,\ldots,W,\ v\in\mathcal{V},
\end{equation}
Replacing both the greedy feedback in Eq.~\eqref{eq:refine}
and the final independent resampling with noise-parameterized
token selection yields
\begin{equation}
\label{eq:cpd}
\begin{aligned}
    &u_j^{(e+1)}
=\mathcal{A}(q_j^{(e)},E_j),\quad e=1,\ldots,J,\\
    &d_j=u_j^{(J+1)},\qquad
    \hat{q}_j=q_j^{(J)}.
\end{aligned}
\end{equation}
This coupling aligns the evolution of latent states with
the emerging draft trajectory (Figure~\ref{fig:teaser}(c)),
making draft generation an integral part of recurrent
refinement rather than a separate sampling operation.
As summarized in Algorithm~\ref{alg:cpd}, CPD preserves
$\textsc{Init}$ and $\textsc{Refine}_e$, requiring no
additional training or model forward passes.

\textbf{Trajectory coherence.}
Under CPD, the sampled trajectory is obtained directly
from the final update of the recurrent refinement process:
\begin{equation}
\label{eq:cpd-trajectories}
    U=u_{1:W}^{(J)},\qquad
    D=u_{1:W}^{(J+1)}.
\end{equation}
For $J>1$, persistent noise ensures that
\begin{equation}
\label{eq:coherent-stability}
    q_j^{(J)}=q_j^{(J-1)}
    \ \Longrightarrow\
    D_j=U_j.
\end{equation}
Unlike independent resampling
(Eq.~\eqref{eq:coherence-survival}), CPD confines trajectory
divergence to refinement process.
When the token trajectory stabilizes, 
$U=D$ and $L_{\mathrm{coh}}=W$.
Consequently, $\Delta_j=0$ for all $j$, reducing the verification discrepancy in Eq.~\eqref{eq:tv-decomposition} to $\delta_j$.
%
Coherent refinement thus enables predictive fidelity to
translate more directly into drafting effectiveness,
without requiring convergence for lossless decoding.

\begin{table*}[t]
\caption{\textbf{Decoding performance across looped language models.}
Percentages indicate throughput gains from CPD over the corresponding drafter.
$^\dagger$ denotes separate official implementations with their own autoregressive references.
$\tau$ is not applicable to LoopSpec and LoopAhead, whose pipelined decoding schemes do not perform block-wise verification.
}
\label{tab:main}
\centering
\setlength{\tabcolsep}{4pt}
\resizebox{0.9\textwidth}{!}{%
\begin{tabular}{@{}cl*{5}{cc}@{}}
\toprule
\multirow{2}{*}{\textbf{Model}} & \multirow{2}{*}{\textbf{Method}} & \multicolumn{2}{c}{\textbf{GSM8K}} & \multicolumn{2}{c}{\textbf{MATH-500}} & \multicolumn{2}{c}{\textbf{HumanEval+}} & \multicolumn{2}{c}{\textbf{MBPP+}} & \multicolumn{2}{c}{\textbf{BBH}} \\
\cmidrule(lr){3-4}\cmidrule(lr){5-6}\cmidrule(lr){7-8}\cmidrule(lr){9-10}\cmidrule(l){11-12}
 &  & Speedup & $\tau$ & Speedup & $\tau$ & Speedup & $\tau$ & Speedup & $\tau$ & Speedup & $\tau$ \\
\midrule
\multicolumn{12}{c}{\boldmath $\mathtt{T=1.0}$, $\,\mathtt{p=0.7}$} \\
\midrule
\multirow{9}{*}{\rotatebox[origin=c]{90}{\shortstack{$\mathtt{Recurrent}$\\$\mathtt{Llama~3.2}$}}} & DAS & 2.75 & 5.3 & 3.45 & 6.7 & 3.61 & 7.0 & 3.41 & 6.6 & 3.89 & 7.5 \\
 & PLD & 1.62 & 1.7 & 2.61 & 2.7 & 3.06 & 3.2 & 2.33 & 2.4 & 3.36 & 3.5 \\
 & Jacobi & 0.68 & 2.7 & 0.72 & 2.9 & 0.74 & 2.9 & 0.74 & 2.9 & 0.77 & 3.0 \\
 & LoopSpec$^\dagger$ & 3.83 & \cellcolor{nagray} & 5.01 & \cellcolor{nagray} & 5.04 & \cellcolor{nagray} & 4.79 & \cellcolor{nagray} & 4.86 & \rightedgecolor{nagray}{} \\
 & LoopAhead$^\dagger$ & 3.20 & \cellcolor{nagray} & 3.63 & \cellcolor{nagray} & 3.73 & \cellcolor{nagray} & 3.80 & \cellcolor{nagray} & 4.02 & \rightedgecolor{nagray}{} \\
\cmidrule(l){2-12}
 & DAS-Wave & 2.42 & 9.6 & 3.42 & 13.7 & 3.89 & 15.4 & 3.47 & 13.7 & 4.58 & 18.4 \\
 & \cellcolor{cpdrow}DAS-Wave \textit{\footnotesize w.}$\mathtt{{CPD}}$ & \cellcolor{cpdrow}3.96\gain{64} & \cellcolor{cpdrow}17.5 & \cellcolor{cpdrow}4.76\gain{39} & \cellcolor{cpdrow}21.4 & \cellcolor{cpdrow}4.81\gain{24} & \cellcolor{cpdrow}21.2 & \cellcolor{cpdrow}4.64\gain{34} & \cellcolor{cpdrow}20.5 & \cellcolor{cpdrow}5.02\gain{10} & \rightedgecolor{cpdrow}{22.4} \\
 & Floodgates & 2.37 & 9.8 & 3.56 & 14.9 & 4.40 & 18.1 & 3.72 & 15.3 & 4.91 & 20.5 \\
 & \cellcolor{cpdrow}Floodgates \textit{\footnotesize w.}$\mathtt{{CPD}}$ & \cellcolor{cpdrow}4.23\gain{78} & \cellcolor{cpdrow}19.3 & \cellcolor{cpdrow}5.26\gain{48} & \cellcolor{cpdrow}24.4 & \cellcolor{cpdrow}5.51\gain{25} & \cellcolor{cpdrow}25.2 & \cellcolor{cpdrow}5.13\gain{38} & \cellcolor{cpdrow}23.3 & \cellcolor{cpdrow}5.65\gain{15} & \rightedgecolor{cpdrow}{26.2} \\
\midrule
\multirow{9}{*}{\rotatebox[origin=c]{90}{\shortstack{$\mathtt{Recurrent}$\\$\mathtt{TinyLlama}$}}} & DAS & 3.11 & 5.6 & 3.66 & 6.6 & 3.96 & 7.1 & 3.78 & 6.8 & 4.19 & 7.5 \\
 & PLD & 1.82 & 1.9 & 2.44 & 2.6 & 2.87 & 3.0 & 2.31 & 2.4 & 3.50 & 3.7 \\
 & Jacobi & 0.79 & 2.9 & 0.79 & 3.0 & 0.79 & 2.9 & 0.80 & 3.0 & 0.80 & 3.0 \\
 & LoopSpec$^\dagger$ & 5.18 & \cellcolor{nagray} & 6.09 & \cellcolor{nagray} & 6.44 & \cellcolor{nagray} & 6.18 & \cellcolor{nagray} & 6.26 & \rightedgecolor{nagray}{} \\
 & LoopAhead$^\dagger$ & 3.45 & \cellcolor{nagray} & 3.71 & \cellcolor{nagray} & 4.74 & \cellcolor{nagray} & 4.20 & \cellcolor{nagray} & 4.14 & \rightedgecolor{nagray}{} \\
\cmidrule(l){2-12}
& DAS-Wave & 3.17 & 10.0 & 4.20 & 13.4 & 4.86 & 15.2 & 4.17 & 13.1 & 5.44 & 17.5 \\
 & \cellcolor{cpdrow}DAS-Wave \textit{\footnotesize w.}$\mathtt{{CPD}}$ & \cellcolor{cpdrow}5.36\gain{69} & \cellcolor{cpdrow}18.1 & \cellcolor{cpdrow}6.09\gain{45} & \cellcolor{cpdrow}20.8 & \cellcolor{cpdrow}6.11\gain{26} & \cellcolor{cpdrow}20.6 & \cellcolor{cpdrow}5.66\gain{36} & \cellcolor{cpdrow}19.1 & \cellcolor{cpdrow}6.27\gain{15} & \rightedgecolor{cpdrow}{21.6} \\
 & Floodgates & 3.17 & 10.5 & 4.19 & 14.0 & 5.19 & 17.1 & 4.35 & 14.3 & 5.72 & 19.3 \\
 & \cellcolor{cpdrow}Floodgates \textit{\footnotesize w.}$\mathtt{{CPD}}$ & \cellcolor{cpdrow}5.70\gain{80} & \cellcolor{cpdrow}20.2 & \cellcolor{cpdrow}6.79\gain{62} & \cellcolor{cpdrow}24.3 & \cellcolor{cpdrow}6.80\gain{31} & \cellcolor{cpdrow}24.0 & \cellcolor{cpdrow}6.18\gain{42} & \cellcolor{cpdrow}21.8 & \cellcolor{cpdrow}6.87\gain{20} & \rightedgecolor{cpdrow}{24.7} \\
\midrule
\multirow{7}{*}{\rotatebox[origin=c]{90}{\shortstack{$\mathtt{Huginn~3.5B}$}}} & DAS & 2.17 & 4.9 & 2.84 & 6.5 & 3.17 & 7.2 & 2.60 & 5.9 & 3.16 & 7.2 \\
& PLD & 1.92 & 2.0 & 3.00 & 3.1 & 3.53 & 3.7 & 2.08 & 2.1 & 3.21 & 3.4 \\
 & Jacobi & 0.67 & 2.8 & 0.71 & 3.0 & 0.73 & 3.0 & 0.67 & 2.8 & 0.71 & 3.0 \\
\cmidrule(l){2-12}
 & DAS-Wave & 2.08 & 9.5 & 3.19 & 14.5 & 3.86 & 17.5 & 2.79 & 12.6 & 3.81 & 17.5 \\
 & \cellcolor{cpdrow}DAS-Wave \textit{\footnotesize w.}$\mathtt{{CPD}}$ & \cellcolor{cpdrow}3.43\gain{64} & \cellcolor{cpdrow}15.9 & \cellcolor{cpdrow}4.39\gain{38} & \cellcolor{cpdrow}20.4 & \cellcolor{cpdrow}4.59\gain{19} & \cellcolor{cpdrow}21.3 & \cellcolor{cpdrow}3.71\gain{33} & \cellcolor{cpdrow}17.1 & \cellcolor{cpdrow}4.48\gain{18} & \rightedgecolor{cpdrow}{21.1} \\
 & Floodgates & 2.08 & 9.7 & 3.48 & 16.1 & 4.30 & 19.8 & 2.58 & 11.9 & 4.04 & 18.9 \\
 & \cellcolor{cpdrow}Floodgates \textit{\footnotesize w.}$\mathtt{{CPD}}$ & \cellcolor{cpdrow}3.62\gain{74} & \cellcolor{cpdrow}17.1 & \cellcolor{cpdrow}4.91\gain{41} & \cellcolor{cpdrow}23.3 & \cellcolor{cpdrow}5.10\gain{19} & \cellcolor{cpdrow}24.0 & \cellcolor{cpdrow}4.01\gain{56} & \cellcolor{cpdrow}18.9 & \cellcolor{cpdrow}4.87\gain{21} & \rightedgecolor{cpdrow}{23.3} \\
\bottomrule
\end{tabular}
}
\end{table*}

\subsection{Theoretical Guarantees}
\label{sec:exactness}
In stateful recurrent refinement, token stabilization need not imply stationary proposal distributions, as carried latent states continue to evolve across rounds.
Sampling noise can therefore influence subsequent proposals through both token feedback and latent state evolution.
We characterize proposal validity through a causal filtration that captures these dependencies beyond the final draft prefix.
%
%
Let $B$ encompass the preceding computational history and
auxiliary drafter randomness. We define the causal filtration
\begin{equation}
\label{eq:filtration}
    \mathcal{F}_j=\sigma(c,N,B,E_1,\ldots,E_j),
    \quad j=0,\ldots,W,
\end{equation}
where $E_{1:W}$ is sampled afresh at each block according to
Eq.~\eqref{eq:persistent-noise}, independently of $\mathcal{F}_0$.
\begin{definition}[Noise causality]
\label{def:causality}
A drafter is \emph{noise-causal} if, for every position $j$,
its proposal $\hat{q}_j$ is $\mathcal{F}_{j-1}$-measurable
and its draft satisfies $d_j=\mathcal{A}(\hat{q}_j,E_j)$.
\end{definition}
Noise causality permits proposal distributions to depend on preceding randomness through token feedback and carried latent states, while excluding dependence on the noise at the current or subsequent positions.
By the independence of $E_j$ from $\mathcal{F}_{j-1}$, the exponential race in Eq.~\eqref{eq:race} yields
\begin{equation}
\label{eq:conditional}
    \Pr(d_j=v\mid\mathcal{F}_{j-1})
    =\hat{q}_j(v),\qquad v\in\mathcal{V}.
\end{equation}
This conditional law generalizes Eq.~\eqref{eq:proposal}
to proposal processes with auxiliary causal randomness, providing a sufficient foundation for lossless
speculative decoding.

\begin{theorem}[Lossless speculative decoding]
\label{thm:exact}
Suppose the drafter is noise-causal at every block.
Given exact target conditionals and fresh, independent
verification randomness, speculative decoding with either
token-level or block-level verification preserves the
target autoregressive distribution in exact arithmetic.
Specifically, for any initial context $c_0$ and finite
generation horizon $T$,
\begin{equation}
\label{eq:distributional-exactness}
    P_{\mathrm{SD}}(y_{1:T}\mid c_0,N)
    =\prod_{t=1}^{T}p_N(y_t\mid c_0,y_{<t}),
\end{equation}
where $y_{1:T}$ denotes the generated continuation and
$p_N$ the target conditionals under fixed latent
initialization $N$.
\end{theorem}

The positional causality of recurrent refinement provides
the structural foundation for CPD to satisfy the above
condition.
\begin{proposition}[Noise causality of CPD]
\label{prop:causal}
Suppose initialization is $\mathcal{F}_0$-measurable,
the refinement schedule is fixed, and each
$\textsc{Refine}_e$ is position-causal and deterministic
given its inputs and $\mathcal{F}_0$.
Then CPD is noise-causal for any fixed window size $W$
and refinement budget $J$.
\end{proposition}
The key invariant is that the input token and carried
latent state at slot $i$ remain $\mathcal{F}_i$-measurable
throughout refinement.
Causal recurrent updates and the next-token readout from
slot $j-1$ ensure that $q_j^{(e)}$ is
$\mathcal{F}_{j-1}$-measurable at every round.
The token-selection rule in Eq.~\eqref{eq:cpd} preserves
this invariant across rounds.
\footnote{Complete proofs are provided in Appendix~\ref{app:proofs}.}

Consequently, speculative decoding with CPD preserves the
target autoregressive distribution for arbitrary fixed
refinement budgets, irrespective of whether the draft
trajectory or latent states have converged.
Trajectory coherence is central to harnessing the multi-token
predictive potential of looped language models, whereas
noise causality provides a sufficient condition for
distributional exactness.

\section{Experiments}
\label{sec:experiments}

\subsection{Experimental Setup}
\label{sec:setup}

\textbf{Models and benchmarks.}
We evaluate four looped language models: Recurrent Llama~3.2, Recurrent TinyLlama,
Recurrent OLMo-2~\citep{mcleish2026teaching}, and
Huginn~3.5B~\citep{geiping2025scaling}.
We consider five benchmarks
spanning mathematical reasoning (GSM8K~\citep{cobbe2021training}
and MATH-500~\citep{hendrycks2021measuring,lightman2024lets}),
code generation (HumanEval+ and
MBPP+~\citep{chen2021evaluating,austin2021program,liu2023is}),
and diverse reasoning tasks (BBH~\citep{suzgun-etal-2023-challenging}).
We use consistent prompts, generation limits, and termination
criteria from lm-evaluation-harness~\citep{eval-harness},
evaluating full test sets in the primary comparisons.
Model-specific exceptions and evaluation details are provided
in Appendix~\ref{app:exp-models} and~\ref{app:exp-protocol}.

\textbf{Compared methods.}
We integrate CPD into two complementary recurrent parallel drafters: the training-free DAS-Wave~\citep{li2026shallow} and Floodgates~\citep{suleymanzade2026looped}, which employs learned drafting adapters.
Their independently resampled counterparts constitute
our primary baselines, enabling controlled comparisons
under identical drafting configurations.
We further compare against DAS~\citep{li2026shallow},
Jacobi decoding~\citep{santilli-etal-2023-accelerating},
prompt lookup decoding~\citep{saxena2023prompt},
LoopSpec~\citep{cho2026loopspec}, and
LoopAhead~\citep{liu2026loopahead}.
More details in Appendix~\ref{app:exp-methods}.

\textbf{Decoding and implementation.}
Following~\citet{suleymanzade2026looped}, our primary sampling
configuration uses temperature~1.0 and top-$p$~0.7.
Greedy decoding serves as a reference for quantifying the greedy--sampling gap.
For both parallel drafters, we use a window size of $W=32$ and $J=24$ refinement rounds, with $k=1$ core iteration per round ($k=2$ for Huginn~3.5B).
CPD introduces no additional hyperparameters and inherits the configuration of its underlying drafter.
Except for LoopSpec and LoopAhead, which use their official implementations, all lossless speculative methods share the Floodgates inference engine and use token-level verification unless otherwise specified.
All experiments use batch size~1 in bfloat16 on a single NVIDIA A100 GPU.

\textbf{Evaluation metrics.}
We measure decoding efficiency in terms of throughput
(tokens/s), speedup relative to autoregressive decoding,
and mean committed tokens per verification ($\tau$).
Throughput is computed over the decoding phase, excluding
prefill, with generated tokens counted up to the termination
boundary.
Speedups are normalized against autoregressive decoding
within the same implementation.
We additionally report task performance to assess empirical
generation quality.
Details are provided in
Appendix~\ref{app:exp-measurement}.

\begin{table}[t]
\caption{\textbf{Decoding performance on Recurrent OLMo-2.} Evaluation settings and notation follow Table~\ref{tab:main}.}
\label{tab:main-olmo}
\centering
\setlength{\tabcolsep}{2.7pt}
\resizebox{0.95\columnwidth}{!}{%
\begin{tabular}{@{}l*{3}{cc}@{}}
\toprule
\multirow{2}{*}{\textbf{Method}} & \multicolumn{2}{c}{\textbf{GSM8K}} & \multicolumn{2}{c}{\textbf{HumanEval+}} & \multicolumn{2}{c}{\textbf{MBPP+}} \\
\cmidrule(lr){2-3}\cmidrule(lr){4-5}\cmidrule(l){6-7}
 & Speedup & $\tau$ & Speedup & $\tau$ & Speedup & $\tau$ \\
\midrule
\multicolumn{7}{c}{\boldmath $\mathtt{T=1.0}$, $\,\mathtt{p=0.7}$} \\
\midrule
DAS & 2.90 & 5.5 & 3.58 & 6.8 & 3.60 & 6.8 \\
PLD & 1.61 & 1.7 & 3.10 & 3.2 & 2.98 & 3.0 \\
Jacobi & 0.69 & 2.7 & 0.76 & 2.9 & 0.77 & 3.0 \\
LoopSpec$^\dagger$ & 4.21 & \cellcolor{nagray} & 4.92 & \cellcolor{nagray} & 5.09 & \rightedgecolor{nagray}{} \\
LoopAhead$^\dagger$ & 3.67 & \cellcolor{nagray} & 4.18 & \cellcolor{nagray} & 4.48 & \rightedgecolor{nagray}{} \\
\midrule
DAS-Wave & 2.74 & 10.4 & 4.15 & 15.6 & 3.95 & 14.8 \\
\leftedgecolor{cpdrow}{DAS-Wave \textit{\footnotesize w.}$\mathtt{{CPD}}$} & \cellcolor{cpdrow}4.57\gain{67} & \cellcolor{cpdrow}18.9 & \cellcolor{cpdrow}5.28\gain{27} & \cellcolor{cpdrow}21.6 & \cellcolor{cpdrow}5.15\gain{30} & \rightedgecolor{cpdrow}{21.2} \\
\bottomrule
\end{tabular}
}
\end{table}

\subsection{Main Results}
\label{sec:main-results}

\begin{figure}[t]
\centering
\includegraphics[width=0.9\columnwidth]{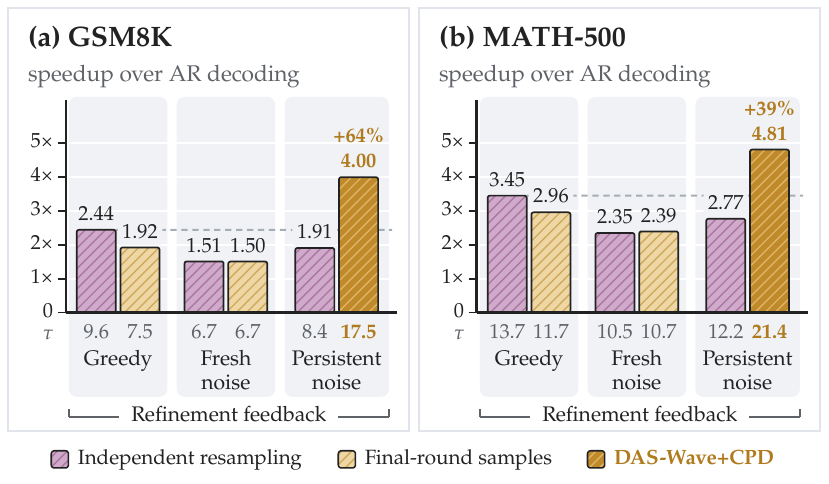}
\caption{\textbf{Ablation of refinement feedback and draft generation.}
Evaluated on Recurrent Llama~3.2 (temperature~1.0,
top-$p$~0.7).
Fresh and persistent noise are drawn per round and per block, respectively.
Drafts are independently resampled from the final proposals or taken directly from the final-round tokens.
Percentages indicate the throughput gains of CPD over the original DAS-Wave. $\tau$ denotes mean committed length.}
\label{fig:ablation}
\end{figure}

\textbf{Consistent acceleration across models and tasks.}
Tables~\ref{tab:main} and~\ref{tab:main-olmo} demonstrate the effectiveness of CPD across diverse looped language models and tasks. Under matched drafting configurations,
CPD improves decoding throughput by 10--80\% across all 33 evaluated combinations.
The geometric mean speedup over autoregressive decoding increases from $3.58\times$ to $4.84\times$ for DAS-Wave and from $3.73\times$ to $5.29\times$ for Floodgates, reaching up to $6.87\times$.
These gains are accompanied by consistent improvements in committed length, without additional training or model forward passes.

\begin{figure*}[t]
\centering
\includegraphics[width=0.92\textwidth]{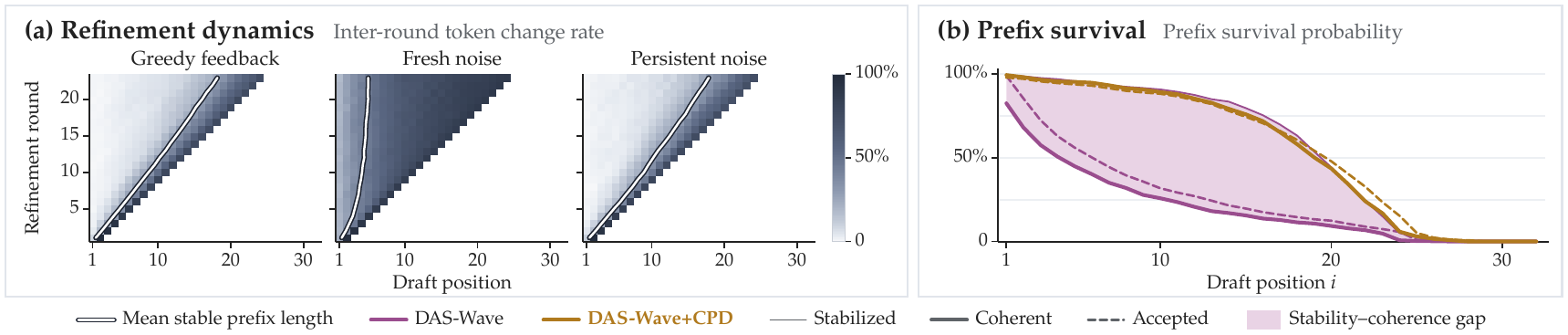}
\caption{\textbf{From trajectory stabilization to draft acceptance.}
Recurrent Llama~3.2 on the first 50 GSM8K problems
($T$~1.0, top-$p$~0.7).
(a) Inter-round token change rates, with lines indicating mean stable prefix lengths. Blank cells denote inactive positions.
(b) Survival probabilities of stabilized, coherent, and accepted prefixes.
Shading denotes the stability--coherence gap.}
\label{fig:dynamics}
\end{figure*}

\textbf{Coherence complements predictive fidelity.}
Across architectures, CPD delivers substantial throughput gains while narrowing the cross-task variation in committed length, reducing the largest max-to-min ratio from $2.1$ to $1.4$.
Notably, Floodgates consistently outperforms DAS-Wave when both incorporate CPD, whereas its advantage under independent resampling is less consistent.
These findings highlight the complementarity between predictive fidelity and trajectory coherence: coherent refinement allows the predictive capabilities of recurrent drafters to translate more effectively into decoding efficiency.

\textbf{Coherence unleashes the potential of parallel refinement.}
The practical value of recurrent parallel drafting becomes particularly evident under coherent refinement.
On GSM8K, DAS-Wave commits nearly twice as many tokens per verification as DAS, yet achieves comparable or lower throughput due to its refinement cost.
With CPD, both parallel drafters achieve $1.3$--$1.9\times$ the throughput of DAS across all evaluated settings.
They also attain normalized speedups comparable to LoopSpec and consistently higher than LoopAhead relative to their respective autoregressive references.
These results highlight the importance of trajectory coherence in converting the multi-token predictive potential of looped language models into practical decoding acceleration.

\subsection{Ablation Analysis}
To disentangle the contributions of persistent-noise refinement and final draft generation, we vary the feedback mechanism and draft selection rule of DAS-Wave while preserving its underlying computational schedule (Figure~\ref{fig:ablation}).

\textbf{Partial coupling is insufficient.}
Retaining final-round greedy tokens degrades drafting efficiency relative to independent resampling.
Fresh-noise feedback destabilizes refinement trajectories, irrespective of the draft selection rule.
Persistent noise facilitates trajectory stabilization, yet independent resampling can disrupt coherence during draft generation.
The benefits of stochastic refinement thus hinge on the interplay between the two design choices.

\textbf{Coherence emerges from joint coupling.}
Combining persistent-noise refinement with direct retention of final-round samples substantially improves drafting effectiveness, increasing $\tau$ from 8.4 to 17.5 on GSM8K and from 12.2 to 21.4 on MATH-500 relative to persistent noise with independent resampling.
The resulting CPD configuration improves throughput over DAS-Wave by 64\% and 39\%, respectively.
These findings highlight the complementary roles of the two design choices: persistent noise maintains consistency across refinement rounds, while retaining final-round samples preserves this coupling during draft generation.
Effective stochastic drafting thus requires coherence throughout the refinement and generation process, rather than stochastic feedback alone.

\subsection{Dynamics of Coherent Refinement}
\label{sec:dynamics}
To understand how coherence develops through recurrent computation and translates into drafting effectiveness, we trace token feedback across refinement rounds and its alignment with the final drafts (Figure~\ref{fig:dynamics}).

\textbf{Refinement stability alone is insufficient.}
Greedy feedback and persistent noise exhibit comparable stabilization dynamics, reaching mean stable prefix lengths of 17.7 and 17.3, respectively, compared with 4.4 under fresh noise.
Inter-round proposal drift (measured by TV distance) is 0.01--0.03 when the preceding token prefix remains unchanged, versus 0.69--0.80 otherwise.
Yet comparable refinement stability need not translate into comparable drafting effectiveness.

\textbf{Coherence preserves the value of recurrent computation.}
Despite comparable trajectory stabilization, DAS-Wave retains a mean coherent prefix of only 6.4 tokens, compared with 17.3 under CPD.
Conditional on acceptance of the preceding drafts, the next draft is accepted with probability 0.99 when its prefix is coherent, versus 0.47 otherwise.
By preserving coherence through draft generation, CPD increases the mean accepted length from 8.1 to 17.6, allowing accumulated recurrent computation to translate into effective multi-token prediction.

\begin{figure}[t]
\centering
\includegraphics[width=0.9\columnwidth]{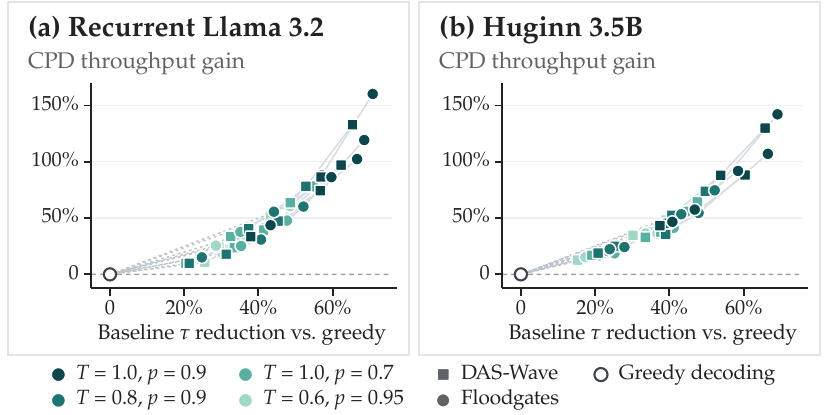}
\caption{\textbf{Coherent drafting under varying decoding stochasticity.}
CPD throughput gains versus the relative reduction in baseline
committed length from greedy decoding
($1-\tau_{\mathrm{ind}}/\tau_{\mathrm{greedy}}$)
across five benchmarks and four sampling configurations.
Lines connect configurations of the same benchmark and drafter.
}
\label{fig:stochasticity}
\end{figure}

\subsection{Robustness to Decoding Stochasticity}
\label{sec:stochasticity}

We examine the interplay between trajectory coherence and decoding stochasticity by evaluating both drafters with and without CPD under four sampling configurations on Recurrent Llama~3.2 and Huginn~3.5B (Table~\ref{tab:settings}).

\textbf{Consistent gains across sampling configurations.}
CPD consistently improves throughput across all 80 evaluated configurations (Figure~\ref{fig:stochasticity}).
Median gains rise from 28\% to 88\%, with throughput more than doubling in several settings.
Under greedy decoding, CPD coincides with its underlying drafter by construction.

\textbf{Coherence mitigates sensitivity to decoding stochasticity.}
Across these two sampling configurations, the range of committed lengths shifts from 10.6--21.9 to 6.1--15.4 for the original drafters, compared with 16.7--26.2 to 14.5--24.5 for their CPD counterparts.
This asymmetry is consistent with our analysis in Section~\ref{sec:understanding}: less concentrated proposals can reduce the probability of preserving the refined trajectory under independent resampling (Eq.~\eqref{eq:coherence-survival}).
By preserving trajectory coherence through draft generation, CPD enables effective utilization of recurrent computation across diverse decoding distributions.

\subsection{Generation Quality and Distributional Fidelity}
\label{sec:quality}
Consistent with Theorem~\ref{thm:exact}, empirical sampling tests reveal no significant deviations from the verifier's distribution, while task performance remains comparable to autoregressive sampling.
CPD also achieves comparable throughput under token-level and block-level verification.
Detailed results on generation quality, additional sampling configurations, random seeds, greedy decoding, and verification schemes are provided in Appendix~\ref{app:results}.

\section{Related Work}
\label{sec:related}

\textbf{Speculative decoding.}
Speculative decoding accelerates autoregressive generation by amortizing target evaluation over multiple draft tokens~\citep{leviathan2023fast,chen2023accelerating}.
Subsequent advances improve drafting efficiency through feature-informed drafters~\citep{li2024eagle,li2025eagle}, multi-token heads~\citep{stern2018blockwise,cai2024medusa}, and block-diffusion models~\citep{chen2026dflash}, while complementary work improves verification~\citep{miao2024specinfer,sun2023spectr,sun2025block} or exploits intermediate computation for self-speculation~\citep{zhang-etal-2024-draft,elhoushi-etal-2024-layerskip}.
Fixed-point formulations of autoregressive generation provide an alternative foundation for iterative parallel decoding~\citep{wiggers2020predictive,song2021accelerating,santilli-etal-2023-accelerating,fu2024break,kou2024cllms}.
Speculative acceleration often diminishes under more stochastic decoding~\citep{xia-etal-2024-unlocking,ouyang-etal-2024-temperature}.
Recent approaches address stochastic drafting through speculative Jacobi decoding~\citep{teng2025accelerating} and learned dependent block proposals~\citep{karimi2026dblast}, while complementary work couples draft and target sampling randomness~\citep{daliri2025coupling,kobus-gunduz-2025-speculative}.
Most closely related, SCD~\citep{so2026speculative} employs coupled sampling for Jacobi decoding in autoregressive visual generation, while XPress~\citep{wang2026xpress} adopts persistent-noise refinement in a learned causal refiner over fixed diffusion drafter features.
Building on the same coupling principle, we investigate how refinement--sampling mismatch limits the utilization of native recurrent computation, and establish exact verification for proposals arising from coupled token and latent state evolution.

\textbf{Efficient inference in looped language models.}
The shared recurrent architecture of looped models~\cite{dehghani2018universal,giannou2023looped,saunshi2025reasoning,geiping2025scaling,zhu2025scaling,mcleish2026teaching} provides a natural substrate for self-speculative decoding.
Recent approaches exploit intermediate recurrent predictions
by overlapping shallow speculation with deeper
verification~\citep{cho2026loopspec,ha2026wavefront,liu2026loopahead,zhu2026loopfill,xiao2026loopskim,du2026copyloop,li2026packloop}.
DAS-Wave~\citep{li2026shallow} instead advances recurrent states through parallel refinement, while
Floodgates~\citep{suleymanzade2026looped} further develops multi-token predictive capabilities through learned drafting adapters.
LoopD~\citep{yang2026loopd} integrates diffusion-based block drafting with recurrent pipelining, while parallel samplers~\citep{geiping2026efficient} accelerate recurrent generation without speculative verification.
Complementary to these advances in predictive capacity and computational scheduling, CPD addresses the coherence between recurrent refinement and stochastic draft generation, allowing native recurrent computation to be more effectively utilized without additional training or model forward passes. 

\section{Conclusion}
This work identifies refinement--sampling mismatch as a structural source of inefficiency in recurrent parallel drafting for looped language models, revealing trajectory coherence as a critical complement to predictive fidelity.
Motivated by this insight, we introduce Coherent Parallel Drafting (CPD), which aligns recurrent latent computation with stochastic draft generation, with theoretical guarantees of distributional exactness irrespective of refinement convergence.
Extensive experiments demonstrate consistent lossless
acceleration across looped language models, drafting
architectures, and sampling regimes, without additional training or model forward passes.

\bibliography{example_paper}

@inproceedings{
geiping2025scaling,
title={Scaling up Test-Time Compute with Latent Reasoning: A Recurrent Depth Approach},
author={Jonas Geiping and Sean Michael McLeish and Neel Jain and John Kirchenbauer and Siddharth Singh and Brian R. Bartoldson and Bhavya Kailkhura and Abhinav Bhatele and Tom Goldstein},
booktitle={The Thirty-ninth Annual Conference on Neural Information Processing Systems},
year={2025},
url={https://openreview.net/forum?id=S3GhJooWIC}
}

@article{zhu2025scaling,
  title={Scaling latent reasoning via looped language models},
  author={Zhu, Rui-Jie and Wang, Zixuan and Hua, Kai and Zhang, Tianyu and Li, Ziniu and Que, Haoran and Wei, Boyi and Wen, Zixin and Yin, Fan and Xing, He and others},
  journal={arXiv preprint arXiv:2510.25741},
  year={2025}
}

@inproceedings{
dehghani2018universal,
title={Universal Transformers},
author={Mostafa Dehghani and Stephan Gouws and Oriol Vinyals and Jakob Uszkoreit and Lukasz Kaiser},
booktitle={International Conference on Learning Representations},
year={2019},
url={https://openreview.net/forum?id=HyzdRiR9Y7},
}

@inproceedings{giannou2023looped,
  title={Looped transformers as programmable computers},
  author={Giannou, Angeliki and Rajput, Shashank and Sohn, Jy-yong and Lee, Kangwook and Lee, Jason D and Papailiopoulos, Dimitris},
  booktitle={International Conference on Machine Learning},
  pages={11398--11442},
  year={2023},
  organization={PMLR}
}

@article{cho2026loopspec,
  title={LoopSpec: Pipelined self-speculative decoding for looped transformers},
  author={Cho, SangLyul and Cui, Langqing and Kim, Sehoon and Han, Dongsu and Han, Insu},
  journal={arXiv preprint arXiv:2609.17184},
  year={2026}
}

@article{liu2026loopahead,
  title={LoopAhead: Speculating Ahead for Faster Decoding in Looped Language Models},
  author={Liu, Zixuan and Xue, Nan and Bao, Rui and Xu, Yuhang and Cao, Xiaofeng and Yao, Jiangchao and Chen, Zhiyong},
  journal={arXiv preprint arXiv:2610.21594},
  year={2026}
}

@inproceedings{
geiping2026efficient,
title={Efficient Parallel Samplers for Recurrent-Depth Models and Their Connection to Diffusion Language Models},
author={Jonas Geiping and Xinyu Yang and Guinan Su},
booktitle={Forty-third International Conference on Machine Learning},
year={2026},
url={https://openreview.net/forum?id=h7WBYYJF1Q}
}

@article{zhu2026loopfill,
  title={LoopFill: Pipelined Multi-Token Speculative Decoding for Looped Transformers},
  author={Zhu, Siqi and Huang, Suozhi and Zhao, Yi and You, Jiaxuan},
  journal={arXiv preprint arXiv:2611.19649},
  year={2026}
}

@article{xiao2026loopskim,
  title={LoopSkim: Lossless Multi-Depth Speculative Decoding for Looped Language Models},
  author={Xiao, Muhan and Li, Shijian},
  journal={arXiv preprint arXiv:2611.19896},
  year={2026}
}

@article{li2026shallow,
  title={Shallow Queries, Mature Values: Depth-Asynchronous Self-Speculation for Looped Transformers},
  author={Li, Guanghao and Su, Zihan and Yu, Hao and Jiang, Jinyang and Ren, Tao and Li, Zehao and Lu, Feng and Tang, Ming and Yuan, Chun},
  journal={arXiv preprint arXiv:2609.34538},
  year={2026}
}

@article{suleymanzade2026looped,
  title={Looped Models are Fast Multi-Token Predictors},
  author={Suleymanzade, Ayhan and McLeish, Sean and Kim, Sehoon and Kim, Jinwoo and Bosselut, Antoine},
  journal={arXiv preprint arXiv:2611.33896},
  year={2026}
}

@article{ha2026wavefront,
  title={WaveFront decoding: Parallelized self-speculative decoding for looped language models},
  author={Ha, Hyeongju and Kim, Jae-Joon},
  journal={arXiv preprint arXiv:2609.23033},
  year={2026}
}

@inproceedings{
mcleish2026teaching,
title={Teaching Pretrained Language Models to Think Deeper with Retrofitted Recurrence},
author={Sean Michael McLeish and Ang Li and John Kirchenbauer and Dayal Singh Kalra and Brian R. Bartoldson and Bhavya Kailkhura and Avi Schwarzschild and Jonas Geiping and Tom Goldstein and Micah Goldblum},
booktitle={Third Conference on Language Modeling},
year={2026},
url={https://openreview.net/forum?id=PXVQTHYwgt}
}

@inproceedings{leviathan2023fast,
  title={Fast inference from transformers via speculative decoding},
  author={Leviathan, Yaniv and Kalman, Matan and Matias, Yossi},
  booktitle={International conference on machine learning},
  pages={19274--19286},
  year={2023},
  organization={PMLR}
}

@article{chen2023accelerating,
  title={Accelerating large language model decoding with speculative sampling},
  author={Chen, Charlie and Borgeaud, Sebastian and Irving, Geoffrey and Lespiau, Jean-Baptiste and Sifre, Laurent and Jumper, John},
  journal={arXiv preprint arXiv:2302.01318},
  year={2023}
}

@inproceedings{
sun2025block,
title={Block Verification Accelerates Speculative Decoding},
author={Ziteng Sun and Uri Mendlovic and Yaniv Leviathan and Asaf Aharoni and Jae Hun Ro and Ahmad Beirami and Ananda Theertha Suresh},
booktitle={The Thirteenth International Conference on Learning Representations},
year={2025},
url={https://openreview.net/forum?id=frsg32u0rO}
}

@inproceedings{
so2026speculative,
title={Speculative Coupled Decoding for Training-Free Lossless Acceleration of Autoregressive Visual Generation},
author={Junhyuk So and Hyunho Kook and Chaeyeon Jang and Eunhyeok Park},
booktitle={Forty-third International Conference on Machine Learning},
year={2026},
url={https://openreview.net/forum?id=ea4sx1kxDz}
}

@article{wang2026xpress,
  title={xPress: Parallel refinement for diffusion drafters in speculative decoding},
  author={Wang, Zheng and Wertheimer, Davis and Lim, Yu Chin Fabian and Srivatsa, Mudhakar and Ganti, Raghu K and Zhang, Minjia and Wang, Naigang},
  journal={arXiv preprint arXiv:2608.02438},
  year={2026}
}

@article{cobbe2021training,
  title={Training verifiers to solve math word problems},
  author={Cobbe, Karl and Kosaraju, Vineet and Bavarian, Mohammad and Chen, Mark and Jun, Heewoo and Kaiser, Lukasz and Plappert, Matthias and Tworek, Jerry and Hilton, Jacob and Nakano, Reiichiro and others},
  journal={arXiv preprint arXiv:2110.14168},
  year={2021}
}

@inproceedings{
hendrycks2021measuring,
title={Measuring Mathematical Problem Solving With the {MATH} Dataset},
author={Dan Hendrycks and Collin Burns and Saurav Kadavath and Akul Arora and Steven Basart and Eric Tang and Dawn Song and Jacob Steinhardt},
booktitle={Thirty-fifth Conference on Neural Information Processing Systems Datasets and Benchmarks Track (Round 2)},
year={2021},
url={https://openreview.net/forum?id=7Bywt2mQsCe}
}

@inproceedings{
lightman2024lets,
title={Let's Verify Step by Step},
author={Hunter Lightman and Vineet Kosaraju and Yuri Burda and Harrison Edwards and Bowen Baker and Teddy Lee and Jan Leike and John Schulman and Ilya Sutskever and Karl Cobbe},
booktitle={The Twelfth International Conference on Learning Representations},
year={2024},
url={https://openreview.net/forum?id=v8L0pN6EOi}
}

@article{chen2021evaluating,
  title={Evaluating large language models trained on code},
  author={Chen, Mark and Tworek, Jerry and Jun, Heewoo and Yuan, Qiming and Pinto, Henrique Ponde De Oliveira and Kaplan, Jared and Edwards, Harri and Burda, Yuri and Joseph, Nicholas and Brockman, Greg and others},
  journal={arXiv preprint arXiv:2107.03374},
  year={2021}
}

@article{austin2021program,
  title={Program synthesis with large language models},
  author={Austin, Jacob and Odena, Augustus and Nye, Maxwell and Bosma, Maarten and Michalewski, Henryk and Dohan, David and Jiang, Ellen and Cai, Carrie and Terry, Michael and Le, Quoc and others},
  journal={arXiv preprint arXiv:2108.07732},
  year={2021}
}

@inproceedings{
liu2023is,
title={Is Your Code Generated by Chat{GPT} Really Correct? Rigorous Evaluation of Large Language Models for Code Generation},
author={Jiawei Liu and Chunqiu Steven Xia and Yuyao Wang and LINGMING ZHANG},
booktitle={Thirty-seventh Conference on Neural Information Processing Systems},
year={2023},
url={https://openreview.net/forum?id=1qvx610Cu7}
}

@inproceedings{suzgun-etal-2023-challenging,
    title = "Challenging {BIG}-Bench Tasks and Whether Chain-of-Thought Can Solve Them",
    author = {Suzgun, Mirac  and
      Scales, Nathan  and
      Sch{\"a}rli, Nathanael  and
      Gehrmann, Sebastian  and
      Tay, Yi  and
      Chung, Hyung Won  and
      Chowdhery, Aakanksha  and
      Le, Quoc  and
      Chi, Ed  and
      Zhou, Denny  and
      Wei, Jason},
    editor = "Rogers, Anna  and
      Boyd-Graber, Jordan  and
      Okazaki, Naoaki",
    booktitle = "Findings of the {A}ssociation for {C}omputational {L}inguistics: {ACL} 2023",
    month = jul,
    year = "2023",
    address = "Toronto, Canada",
    publisher = "Association for Computational Linguistics",
    url = "https://aclanthology.org/2023.findings-acl.824/",
    doi = "10.18653/v1/2023.findings-acl.824",
    pages = "13003--13051"
}

@misc{eval-harness,
  author       = {Gao, Leo and Tow, Jonathan and Abbasi, Baber and Biderman, Stella and Black, Sid and DiPofi, Anthony and Foster, Charles and Golding, Laurence and Hsu, Jeffrey and Le Noac'h, Alain and Li, Haonan and McDonell, Kyle and Muennighoff, Niklas and Ociepa, Chris and Phang, Jason and Reynolds, Laria and Schoelkopf, Hailey and Skowron, Aviya and Sutawika, Lintang and Tang, Eric and Thite, Anish and Wang, Ben and Wang, Kevin and Zou, Andy},
  title        = {The Language Model Evaluation Harness},
  month        = 07,
  year         = 2024,
  publisher    = {Zenodo},
  version      = {v0.4.3},
  doi          = {10.5281/zenodo.12608602},
  url          = {https://zenodo.org/records/12608602}
}

@article{grattafiori2024llama,
  title={The llama 3 herd of models},
  author={Grattafiori, Aaron and Dubey, Abhimanyu and Jauhri, Abhinav and Pandey, Abhinav and Kadian, Abhishek and Al-Dahle, Ahmad and Letman, Aiesha and Mathur, Akhil and Schelten, Alan and Vaughan, Alex and others},
  journal={arXiv preprint arXiv:2407.21783},
  year={2024}
}

@article{zhang2024tinyllama,
  title={Tinyllama: An open-source small language model},
  author={Zhang, Peiyuan and Zeng, Guangtao and Wang, Tianduo and Lu, Wei},
  journal={arXiv preprint arXiv:2401.02385},
  year={2024}
}

@article{olmo20242,
  title={2 OLMo 2 Furious},
  author={OLMo, Team and Walsh, Pete and Soldaini, Luca and Groeneveld, Dirk and Lo, Kyle and Arora, Shane and Bhagia, Akshita and Gu, Yuling and Huang, Shengyi and Jordan, Matt and others},
  journal={arXiv preprint arXiv:2501.00656},
  year={2024}
}

@inproceedings{santilli-etal-2023-accelerating,
    title = "Accelerating Transformer Inference for Translation via Parallel Decoding",
    author = "Santilli, Andrea  and
      Severino, Silvio  and
      Postolache, Emilian  and
      Maiorca, Valentino  and
      Mancusi, Michele  and
      Marin, Riccardo  and
      Rodola, Emanuele",
    editor = "Rogers, Anna  and
      Boyd-Graber, Jordan  and
      Okazaki, Naoaki",
    booktitle = "Proceedings of the 61st Annual Meeting of the {A}ssociation for {C}omputational {L}inguistics (Volume 1: Long Papers)",
    month = jul,
    year = "2023",
    address = "Toronto, Canada",
    publisher = "Association for Computational Linguistics",
    url = "https://aclanthology.org/2023.acl-long.689/",
    doi = "10.18653/v1/2023.acl-long.689",
    pages = "12336--12355"
}

@misc{saxena2023prompt,
    title = {Prompt Lookup Decoding},
    author = {Apoorv Saxena},
    year = {2023},
    month = {November},
    url = {https://github.com/apoorvumang/prompt-lookup-decoding/}
}

@inproceedings{
zheng2024sglang,
title={{SGL}ang: Efficient Execution of Structured Language Model Programs},
author={Lianmin Zheng and Liangsheng Yin and Zhiqiang Xie and Chuyue Sun and Jeff Huang and Cody Hao Yu and Shiyi Cao and Christos Kozyrakis and Ion Stoica and Joseph E. Gonzalez and Clark Barrett and Ying Sheng},
booktitle={The Thirty-eighth Annual Conference on Neural Information Processing Systems},
year={2024},
url={https://openreview.net/forum?id=VqkAKQibpq}
}

@inproceedings{
li2024eagle,
title={{EAGLE}: Speculative Sampling Requires Rethinking Feature Uncertainty},
author={Yuhui Li and Fangyun Wei and Chao Zhang and Hongyang Zhang},
booktitle={Forty-first International Conference on Machine Learning},
year={2024},
url={https://openreview.net/forum?id=1NdN7eXyb4}
}

@inproceedings{
cai2024medusa,
title={Medusa: Simple {LLM} Inference Acceleration Framework with Multiple Decoding Heads},
author={Tianle Cai and Yuhong Li and Zhengyang Geng and Hongwu Peng and Jason D. Lee and Deming Chen and Tri Dao},
booktitle={Forty-first International Conference on Machine Learning},
year={2024},
url={https://openreview.net/forum?id=PEpbUobfJv}
}

@inproceedings{
chen2026dflash,
title={{DF}lash: Block Diffusion for Flash Speculative Decoding},
author={Jian Chen and Yesheng Liang and Zhijian Liu},
booktitle={Forty-third International Conference on Machine Learning},
year={2026},
url={https://openreview.net/forum?id=Oz335dV48X}
}

@inproceedings{zhang-etal-2024-draft,
    title = "Draft {\&} Verify: Lossless Large Language Model Acceleration via Self-Speculative Decoding",
    author = "Zhang, Jun  and
      Wang, Jue  and
      Li, Huan  and
      Shou, Lidan  and
      Chen, Ke  and
      Chen, Gang  and
      Mehrotra, Sharad",
    editor = "Ku, Lun-Wei  and
      Martins, Andre  and
      Srikumar, Vivek",
    booktitle = "Proceedings of the 62nd Annual Meeting of the {A}ssociation for {C}omputational {L}inguistics (Volume 1: Long Papers)",
    month = aug,
    year = "2024",
    address = "Bangkok, Thailand",
    publisher = "Association for Computational Linguistics",
    url = "https://aclanthology.org/2024.acl-long.607/",
    doi = "10.18653/v1/2024.acl-long.607",
    pages = "11263--11282"
}

@inproceedings{elhoushi-etal-2024-layerskip,
    title = "{L}ayer{S}kip: Enabling Early Exit Inference and Self-Speculative Decoding",
    author = "Elhoushi, Mostafa  and
      Shrivastava, Akshat  and
      Liskovich, Diana  and
      Hosmer, Basil  and
      Wasti, Bram  and
      Lai, Liangzhen  and
      Mahmoud, Anas  and
      Acun, Bilge  and
      Agarwal, Saurabh  and
      Roman, Ahmed  and
      Aly, Ahmed  and
      Chen, Beidi  and
      Wu, Carole-Jean",
    editor = "Ku, Lun-Wei  and
      Martins, Andre  and
      Srikumar, Vivek",
    booktitle = "Proceedings of the 62nd Annual Meeting of the {A}ssociation for {C}omputational {L}inguistics (Volume 1: Long Papers)",
    month = aug,
    year = "2024",
    address = "Bangkok, Thailand",
    publisher = "Association for Computational Linguistics",
    url = "https://aclanthology.org/2024.acl-long.681/",
    doi = "10.18653/v1/2024.acl-long.681",
    pages = "12622--12642"
}

@article{yang2026loopd,
  title={LoopD: Diffusion Drafting for Looped Language Models},
  author={Yang, Wanqi and Liu, Shiwei},
  journal={arXiv preprint arXiv:2612.03418},
  year={2026}
}

@inproceedings{song2021accelerating,
  title={Accelerating feedforward computation via parallel nonlinear equation solving},
  author={Song, Yang and Meng, Chenlin and Liao, Renjie and Ermon, Stefano},
  booktitle={International Conference on Machine Learning},
  pages={9791--9800},
  year={2021},
  organization={PMLR}
}

@inproceedings{
teng2025accelerating,
title={Accelerating Auto-regressive Text-to-Image Generation with Training-free Speculative Jacobi Decoding},
author={Yao Teng and Han Shi and Xian Liu and Xuefei Ning and Guohao Dai and Yu Wang and Zhenguo Li and Xihui Liu},
booktitle={The Thirteenth International Conference on Learning Representations},
year={2025},
url={https://openreview.net/forum?id=LZfjxvqw0N}
}

@inproceedings{
li2025eagle,
title={{EAGLE}-3: Scaling up Inference Acceleration of Large Language Models via Training-Time Test},
author={Yuhui Li and Fangyun Wei and Chao Zhang and Hongyang Zhang},
booktitle={The Thirty-ninth Annual Conference on Neural Information Processing Systems},
year={2025},
url={https://openreview.net/forum?id=4exx1hUffq}
}

@inproceedings{xia-etal-2024-unlocking,
    title = "Unlocking Efficiency in Large Language Model Inference: A Comprehensive Survey of Speculative Decoding",
    author = "Xia, Heming  and
      Yang, Zhe  and
      Dong, Qingxiu  and
      Wang, Peiyi  and
      Li, Yongqi  and
      Ge, Tao  and
      Liu, Tianyu  and
      Li, Wenjie  and
      Sui, Zhifang",
    editor = "Ku, Lun-Wei  and
      Martins, Andre  and
      Srikumar, Vivek",
    booktitle = "Findings of the {A}ssociation for {C}omputational {L}inguistics: {ACL} 2024",
    month = aug,
    year = "2024",
    address = "Bangkok, Thailand",
    publisher = "Association for Computational Linguistics",
    url = "https://aclanthology.org/2024.findings-acl.456/",
    doi = "10.18653/v1/2024.findings-acl.456",
    pages = "7655--7671"
}

@inproceedings{ouyang-etal-2024-temperature,
    title = "Temperature-Centric Investigation of Speculative Decoding with Knowledge Distillation",
    author = "Ouyang, Siru  and
      Wang, Shuohang  and
      Jiang, Minhao  and
      Zhong, Ming  and
      Yu, Donghan  and
      Han, Jiawei  and
      Shen, Yelong",
    editor = "Al-Onaizan, Yaser  and
      Bansal, Mohit  and
      Chen, Yun-Nung",
    booktitle = "Findings of the {A}ssociation for {C}omputational {L}inguistics: {EMNLP} 2024",
    month = nov,
    year = "2024",
    address = "Miami, Florida, USA",
    publisher = "Association for Computational Linguistics",
    url = "https://aclanthology.org/2024.findings-emnlp.767/",
    doi = "10.18653/v1/2024.findings-emnlp.767",
    pages = "13125--13137"
}

@inproceedings{miao2024specinfer,
  title={Specinfer: Accelerating large language model serving with tree-based speculative inference and verification},
  author={Miao, Xupeng and Oliaro, Gabriele and Zhang, Zhihao and Cheng, Xinhao and Wang, Zeyu and Zhang, Zhengxin and Wong, Rae Ying Yee and Zhu, Alan and Yang, Lijie and Shi, Xiaoxiang and others},
  booktitle={Proceedings of the 29th ACM International Conference on Architectural Support for Programming Languages and Operating Systems, Volume 3},
  pages={932--949},
  year={2024}
}

@article{stern2018blockwise,
  title={Blockwise parallel decoding for deep autoregressive models},
  author={Stern, Mitchell and Shazeer, Noam and Uszkoreit, Jakob},
  journal={Advances in Neural Information Processing Systems},
  volume={31},
  year={2018}
}

@inproceedings{
sun2023spectr,
title={SpecTr: Fast Speculative Decoding via Optimal Transport},
author={Ziteng Sun and Ananda Theertha Suresh and Jae Hun Ro and Ahmad Beirami and Himanshu Jain and Felix Yu},
booktitle={Thirty-seventh Conference on Neural Information Processing Systems},
year={2023},
url={https://openreview.net/forum?id=SdYHLTCC5J}
}

@inproceedings{wiggers2020predictive,
  title={Predictive sampling with forecasting autoregressive models},
  author={Wiggers, Auke and Hoogeboom, Emiel},
  booktitle={International Conference on Machine Learning},
  pages={10260--10269},
  year={2020},
  organization={PMLR}
}

@inproceedings{
fu2024break,
title={Break the Sequential Dependency of {LLM} Inference Using Lookahead Decoding},
author={Yichao Fu and Peter Bailis and Ion Stoica and Hao Zhang},
booktitle={Forty-first International Conference on Machine Learning},
year={2024},
url={https://openreview.net/forum?id=eDjvSFOkXw}
}

@inproceedings{
kou2024cllms,
title={{CLLM}s: Consistency Large Language Models},
author={Siqi Kou and Lanxiang Hu and Zhezhi He and Zhijie Deng and Hao Zhang},
booktitle={Forty-first International Conference on Machine Learning},
year={2024},
url={https://openreview.net/forum?id=8uzBOVmh8H}
}

@article{karimi2026dblast,
  title={DBLAST: Dependent block drafting for stochastic speculative decoding},
  author={Karimi, Amirmohammad and Gao, Chao and Hassanpour, Negar},
  journal={arXiv preprint arXiv:2608.05448},
  year={2026}
}

@inproceedings{daliri2025coupling,
  title={Coupling without communication and drafter-invariant speculative decoding},
  author={Daliri, Majid and Musco, Christopher and Suresh, Ananda Theertha},
  booktitle={2025 IEEE International Symposium on Information Theory (ISIT)},
  pages={1--6},
  year={2025},
  organization={IEEE}
}

@inproceedings{kobus-gunduz-2025-speculative,
    title = "Speculative Sampling via Exponential Races",
    author = "Kobus, Szymon  and
      Gunduz, Deniz",
    editor = "Che, Wanxiang  and
      Nabende, Joyce  and
      Shutova, Ekaterina  and
      Pilehvar, Mohammad Taher",
    booktitle = "Findings of the {A}ssociation for {C}omputational {L}inguistics: {ACL} 2025",
    month = jul,
    year = "2025",
    address = "Vienna, Austria",
    publisher = "Association for Computational Linguistics",
    url = "https://aclanthology.org/2025.findings-acl.936/",
    doi = "10.18653/v1/2025.findings-acl.936",
    pages = "18189--18204",
    ISBN = "979-8-89176-256-5"
}

@inproceedings{
saunshi2025reasoning,
title={Reasoning with Latent Thoughts: On the Power of Looped Transformers},
author={Nikunj Saunshi and Nishanth Dikkala and Zhiyuan Li and Sanjiv Kumar and Sashank J. Reddi},
booktitle={The Thirteenth International Conference on Learning Representations},
year={2025},
url={https://openreview.net/forum?id=din0lGfZFd}
}

@article{du2026copyloop,
  title={CopyLoop: Fast Looped Transformer Decoding via Context Copying and Shallow Screening},
  author={Du, Wenyu and Chung, Stephen},
  journal={arXiv preprint arXiv:2610.38822},
  year={2026}
}

@article{li2026packloop,
  title={PackLoop: Row-Packed Self-Speculative Decoding for Looped Language Models under Concurrency},
  author={Li, Runguo and Lu, Dezhen},
  journal={arXiv preprint arXiv:2611.30205},
  year={2026}
}
\bibliographystyle{icml2027}

\newpage
\appendix
\onecolumn
\section{Experimental Details}
\label{app:exp}

\subsection{Models}
\label{app:exp-models}

We evaluate four publicly available looped language models (Table~\ref{tab:app-models}). 
Recurrent Llama~3.2, Recurrent TinyLlama, and Recurrent OLMo-2 introduce recurrence into pretrained Llama~3.2~1B~\citep{grattafiori2024llama}, TinyLlama~1.1B~\citep{zhang2024tinyllama}, and OLMo-2~1B~\citep{olmo20242} models~\citep{mcleish2026teaching}, respectively, whereas Huginn~3.5B is pretrained from scratch~\citep{geiping2025scaling}. 
All four models are trained with randomized recurrent depths and follow the prelude--core--coda architecture in Eq.~\eqref{eq:looped}. 
Within the shared inference engine, we fix the random latent initialization at each absolute position across methods, consistent with conditioning on $N$ in Theorem~\ref{thm:exact}.

\begin{table}[h]
\caption{{Evaluated models and checkpoints.}}
\label{tab:app-models}
\centering
\small
\begin{tabular}{@{}lp{0.65\linewidth}@{}}
\toprule
Model & Hugging Face checkpoint \\
\midrule
Recurrent Llama~3.2 & {\footnotesize\texttt{smcleish/Recurrent-Llama-3.2-}\texttt{train-recurrence-32}} \\
Recurrent TinyLlama & {\footnotesize\texttt{smcleish/Recurrent-TinyLlama-}\texttt{3T-train-recurrence-32}} \\
Recurrent OLMo-2 & {\footnotesize\texttt{smcleish/Recurrent-OLMo-2-0425-}\texttt{train-recurrence-32}} \\
Huginn~3.5B & {\footnotesize\texttt{tomg-group-umd/huginn-0125}} \\
\bottomrule
\end{tabular}
\end{table}

\subsection{Benchmarks and Evaluation Protocol}
\label{app:exp-protocol}

\textbf{Evaluation protocol.}
We follow the LoopSpec evaluation protocol~\citep{cho2026loopspec} in lm-evaluation-harness~\citep{eval-harness} (Table~\ref{tab:app-tasks}), including prompts requesting
self-contained Python scripts for HumanEval+ and MBPP+.

\begin{table}[h]
\caption{\textbf{Benchmark evaluation protocol.} Generation terminates
at the first applicable stop string, the end-of-sequence token, or
the maximum generation length. Model-specific limits are described
in the text.}
\label{tab:app-tasks}
\centering
\small
\begin{tabular}{@{}lrp{0.24\linewidth}p{0.24\linewidth}r@{}}
\toprule
Benchmark & Problems & Prompt & Stop strings & Max. new tokens \\
\midrule
GSM8K & 1,319 & 3-shot, chain of thought & \texttt{Q:} & 512 \\
MATH-500 & 500 & 4-shot & \texttt{Problem:} & 2,048 \\
BBH (27 subtasks) & 6,511 & 3-shot, chain of thought & \texttt{Q}, blank line & 1,024 \\
HumanEval+ & 164 & 0-shot & end of code block, test code & 1,024 \\
MBPP+ & 378 & 0-shot & end of code block, test code & 1,024 \\
\bottomrule
\end{tabular}
\end{table}


\textbf{Evaluation coverage of Recurrent OLMo-2.}
%
Recurrent OLMo-2 exhibits pronounced prompt-length-dependent generation behavior under autoregressive sampling.
On BBH, 85--90\% of generations for prompts exceeding
1,200 tokens reach the generation limit, compared with less than 5\% for Recurrent Llama~3.2
(Table~\ref{tab:app-olmo}).
A similar pattern emerges on MATH-500, where the proportion of generations reaching the limit increases from 12\% to 59\% across prompt-length groups, compared with 6--19\% for Recurrent Llama~3.2.
Measured in Recurrent OLMo-2 tokens, prompts in GSM8K,
HumanEval+, and MBPP+ contain at most 467 tokens, whereas
MATH-500 prompts contain at least 667 tokens.
We therefore focus the primary comparison on the former
three benchmarks, report MATH-500 separately, and omit
BBH from the main comparison.
On GSM8K, 29\% of autoregressive generations reach the
generation limit, with post-answer continuations accounting
for approximately half of the generated tokens.
Under the common evaluation protocol, mean committed lengths
before and after the stated answer differ by at most 7\%
across methods reporting $\tau$.

\begin{table}[ht]
\caption{\textbf{Long-context behavior of Recurrent OLMo-2 on BBH.}
Autoregressive sampling at temperature~1.0 and top-$p$~0.7 on the
full test set, stratified by prompt length in Recurrent OLMo-2 tokens.
Both models receive identical textual prompts.}
\label{tab:app-olmo}
\centering
\small
\begin{tabular}{@{}lrrrrr@{}}
\toprule
& & \multicolumn{2}{c}{Reaching the limit} & \multicolumn{2}{c}{Mean output length} \\
\cmidrule(lr){3-4}\cmidrule(l){5-6}
Prompt length & Problems & OLMo-2 & Llama~3.2 & OLMo-2 & Llama~3.2 \\
\midrule
$<$600 & 757 & 2\% & 0\% & 107 & 91 \\
600--800 & 1,122 & 7\% & 2\% & 192 & 135 \\
800--1,000 & 3,045 & 26\% & 13\% & 436 & 316 \\
1,000--1,200 & 808 & 29\% & 3\% & 427 & 182 \\
1,200--1,400 & 253 & 90\% & 4\% & 937 & 316 \\
$\geq$1,400 & 526 & 85\% & 4\% & 890 & 297 \\
\midrule
All & 6,511 & 28\% & 7\% & 411 & 241 \\
\bottomrule
\end{tabular}
\end{table}

\subsection{Compared Methods}
\label{app:exp-methods}

\paragraph{Recurrent parallel drafters.}
We assess the effect of CPD through controlled comparisons on DAS-Wave and Floodgates under matched drafting configurations (Table~\ref{tab:app-methods}).
We adopt the DAS-Wave implementation and configuration
of \citet{suleymanzade2026looped}, together with the
released Floodgates drafting adapters.
Both use $W=32$ and $J=24$, with $k=1$ core iteration per round ($k=2$ for Huginn~3.5B). 
The Floodgates refinement budget corresponds to the elastic budget selected by its authors on held-out problems. 
No Floodgates adapter is available for Recurrent OLMo-2 in the release used here. 
CPD inherits the initialization, computational schedule,
and any learned adapters of the underlying drafter,
requiring no additional training or hyperparameters.
%
Our primary baselines retain greedy feedback and independently sample the final drafts, providing a controlled comparison with CPD under stochastic decoding.

\begin{table}[t]
\caption{\textbf{Compared methods and configurations.} ``Engine''
refers to the inference engine of \citet{suleymanzade2026looped},
with a shared autoregressive reference and token-level verification
unless otherwise specified. Training refers to the underlying
speculative method; CPD requires no additional training. $W$, $J$,
and $k$ denote the window size, number of refinement rounds, and
core iterations per round, respectively.}
\label{tab:app-methods}
\centering
\small
\begin{tabular}{@{}lllp{0.49\linewidth}@{}}
\toprule
Method & Training & Implementation & Configuration \\
\midrule
DAS-Wave & None & Engine & $W=32$, $J=24$, $k=1$ (2 on Huginn); greedy feedback and independent resampling \\
DAS-Wave+CPD & None & Engine & Same budget; persistent noise and final-round drafts \\
Floodgates & Adapters & Engine & Released drafters; $W=32$, $J=24$, same $k$ as DAS-Wave \\
Floodgates+CPD & Adapters & Engine & Same budget; persistent noise and final-round drafts \\
\midrule
DAS & None & Engine & 8 sequential drafts, each at depth $r=2$ ($r=4$ on Huginn) \\
Jacobi decoding & None & Engine & Window size 32; two full-depth passes per verification \\
PLD & None & Engine & $(n,\gamma)=(3,12)$ \\
LoopSpec & None & Official (SGLang) & Proposal depths $(d_1,d_2)=(2,8)$ \\
LoopAhead & Drafter & Official & Released drafters; default configuration \\
\bottomrule
\end{tabular}
\end{table}

\paragraph{Other lossless baselines.}
DAS, Jacobi decoding, and prompt lookup decoding (PLD) use the implementations of \citet{suleymanzade2026looped}. 
For PLD, we compare $(n,\gamma)\in\{(2,8),(3,12)\}$ on Recurrent Llama~3.2 and use $(3,12)$ for all models, as it achieves higher throughput on all
five benchmarks. 
LoopSpec~\citep{cho2026loopspec} uses its official SGLang implementation~\citep{zheng2024sglang} and the recommended dual-proposal configuration; Huginn~3.5B is not supported.
LoopAhead~\citep{liu2026loopahead} uses its official implementation and released drafters under the default method configuration, with our prompts and sampling settings. 
No LoopAhead drafter is available for Huginn~3.5B in the release used here.


\subsection{Decoding and Implementation}
\label{app:exp-decoding}

\paragraph{Sampling configurations.}
Our primary experiments use temperature~1.0 and top-$p$~0.7, following \citet{suleymanzade2026looped}. These parameters define the decoding transformation $\Pi$ in Eq.~\eqref{eq:looped}. 
Within the shared engine, stochastic draft distributions use the same transformation as the target; CPD applies it at every refinement round. 
To assess robustness, we additionally evaluate
\[
    (T,\text{top-}p)\in\{(1.0,0.9),(0.8,0.9),(0.6,0.95)\}
\]
on Recurrent Llama~3.2 and Huginn~3.5B, covering the sampling configuration of LoopAhead and LoopSkim~\citep{liu2026loopahead,xiao2026loopskim} and that used for reasoning models by \citet{suleymanzade2026looped}.
These experiments include autoregressive decoding, DAS-Wave, Floodgates, and their CPD variants on all five benchmarks.

\paragraph{Greedy decoding.}
Greedy decoding provides a reference for quantifying the \mbox{greedy--sampling} gap, since CPD recovers the underlying greedy refinement procedure under constant noise. 

\paragraph{Implementation of CPD.}
At each draft block, the engine draws independent unit-rate exponential noise via
\begin{equation*}
    E_j(v)=-\log \zeta_j(v),\qquad
    \zeta_j(v)\overset{\mathrm{i.i.d.}}{\sim}\operatorname{Unif}(0,1).
\end{equation*}
The noise vectors remain fixed across refinement rounds. 
At round $e$, the readout from slot $j-1$ is transformed by $\Pi$ into $q_j^{(e)}$, and the feedback token is selected by $\mathcal{A}(q_j^{(e)},E_j)$. 
The verifier receives the final-round samples and their corresponding proposal distributions directly, as specified in Algorithm~\ref{alg:cpd}. 
CPD replaces greedy token selection with a probability transformation and exponential race at each round, retaining the same model forward passes and eliminating final resampling.

\paragraph{Execution environment.}
The evaluated models use $R=32$ recurrent iterations for target
decoding. All methods operate on a single request (batch size~1) in
bfloat16 on an NVIDIA A100 80GB GPU. The shared inference engine uses CUDA
graphs and static, depth-specific key--value caches for both
autoregressive and speculative decoding. Unless otherwise specified,
its speculative methods use token-level verification. LoopSpec and LoopAhead retain their official implementations.

\subsection{Evaluation Metrics and Measurement}
\label{app:exp-measurement}

\paragraph{Timing protocol.}
We measure the decoding phase, excluding prompt prefill. For each model, benchmark, and decoding configuration, all methods in the shared engine are evaluated on the same GPU against a common autoregressive run. 
All timed runs have exclusive access to the GPU.
LoopSpec is timed using SGLang's server-side decoding statistics after three untimed warm-up requests and normalized against SGLang's autoregressive decoding of the same prompts. 
LoopAhead uses the timing and autoregressive reference of its official evaluation script.
Relative to the shared engine, the autoregressive
implementations of SGLang and LoopAhead achieve
0.60--0.85$\times$ and 0.80--0.88$\times$ throughput,
respectively. Cross-implementation comparisons therefore report absolute throughput alongside speedup over the corresponding autoregressive reference.

\paragraph{Evaluation metrics.}
Let $n_i$ and $t_i$ be the number of generated tokens counted up
to the first stop string and the measured decoding time for problem
$i$, respectively. We define aggregate throughput and speedup as
\begin{equation*}
    \mathrm{TPS}=\frac{\sum_i n_i}{\sum_i t_i},\qquad
    \mathrm{Speedup}=\frac{\mathrm{TPS}_{\mathrm{method}}}
    {\mathrm{TPS}_{\mathrm{AR}}},
\end{equation*}
where the autoregressive reference is evaluated on the same problems
within the same implementation. Speedups aggregated across benchmarks
are computed as geometric means. 
For block-based methods, we also report $\tau=K+1$,
as defined in Section~\ref{sec:prelim}, averaged over
verification steps.
This metric is omitted for LoopSpec and LoopAhead because their pipelined steps do not verify a draft block.

\paragraph{Empirical assessment of sampling correctness.}
Complementing the theoretical guarantee in
Theorem~\ref{thm:exact}, we assess sampling correctness at
fixed contexts on Recurrent Llama~3.2 (temperature~1.0,
top-$p$~0.7).
Across autoregressive sampling and DAS-Wave+CPD with
token-level or block-level verification, $\chi^2$
goodness-of-fit tests against the verifier's distribution
detect no significant deviations at the 5\% level
(3,000 draws per method; 12 tests; minimum $p$-value of 0.07).
We additionally compare task accuracy against autoregressive
sampling.
The theoretical guarantee holds in exact arithmetic;
finite-precision differences between batched verification
and single-token evaluation may affect the computed target
distributions.

\section{Theoretical Analysis}
\label{app:proofs}

\paragraph{Setup.}
\label{app:proof-setup}
Let $c_0$ be the initial context and $c=x_{\leq L}$ the committed
prefix at the beginning of a speculative block. Following
Section~\ref{sec:prelim}, we condition on the latent initialization
$N$ throughout and write $p$ for $p_N$ when the dependence on $N$
is implicit. The vocabulary $\mathcal V$ is finite. All distributions are
normalized, with temperature scaling and truncation included
as prescribed by the decoding procedure.

We use the filtration in Eq.~\eqref{eq:filtration}, where $B$
encompasses the preceding computational history and auxiliary
drafter randomness. The noise $E_{1:W}$ is freshly sampled according
to Eq.~\eqref{eq:persistent-noise}, independently of
$\mathcal F_0=\sigma(c,N,B)$. In particular, $E_j$ is independent
of $\mathcal F_{j-1}$. Acceptance, correction, and bonus sampling
use mutually independent random variables, independent of
$\mathcal F_W$. These assumptions hold at every block.

The verifier evaluates the exact target conditionals
\begin{equation}
\label{eq:app-target}
    p_j=p_N(\cdot\mid c,d_{<j}),\qquad j=1,\ldots,W+1,
\end{equation}
on the actual drafts, using the prescribed initialization at each
absolute position and the corresponding full-depth target caches,
not approximate draft states. The retained proposal $\hat q_j$
is the normalized distribution used to sample $d_j$. We work in
exact arithmetic and initially ignore sequence termination.

\subsection{Sampling representation and noise causality}
\label{app:race}

\begin{lemma}[Conditional exponential race]
\label{lem:race}
Let $q$ be a $\mathcal G$-measurable categorical distribution
on $\mathcal V$, and let $E$ have independent $\operatorname{Exp}(1)$
entries, independently of the $\sigma$-algebra $\mathcal G$.
Then the selection rule in Eq.~\eqref{eq:race} satisfies
\begin{equation}
\label{eq:app-race-law}
    \Pr(\mathcal A(q,E)=v\mid\mathcal G)=q(v).
\end{equation}
\end{lemma}

\begin{proof}
Conditional on $\mathcal G$, the distribution $q$ is fixed. For
$q(v)>0$, the waiting time $T_v=E(v)/q(v)$ is exponential with
rate $q(v)$; set $T_v=+\infty$ when $q(v)=0$. The finite waiting
times are conditionally independent and have no ties almost
surely. For $q(v)>0$,
\begin{align*}
 &\Pr(T_v=\min_{w\in\mathcal V}T_w\mid\mathcal G)\\
 &\quad=\int_0^\infty q(v)e^{-q(v)t}
          \prod_{w\ne v}e^{-q(w)t}\,\mathrm dt\\
 &\quad=q(v)\int_0^\infty e^{-t}\,\mathrm dt=q(v),
\end{align*}
where $\sum_w q(w)=1$. Zero-mass tokens cannot win the race.
Since minimizing $E(v)/q(v)$ is equivalent to maximizing
$q(v)/E(v)$, the result follows. We use a fixed tie-breaking
rule so that $\mathcal A$ is a measurable function on its
entire domain.
\end{proof}

\paragraph{Conditional proposal validity.}
For a noise-causal drafter (Definition~\ref{def:causality}),
$\hat q_j$ is $\mathcal F_{j-1}$-measurable and
$d_j=\mathcal A(\hat q_j,E_j)$ is $\mathcal F_j$-measurable.
Consequently, $d_{<j}$ and $p_j$ are $\mathcal F_{j-1}$-measurable,
and $p_{W+1}$ is $\mathcal F_W$-measurable. Applying
Lemma~\ref{lem:race} gives Eq.~\eqref{eq:conditional}:
\begin{equation*}
    \Pr(d_j=v\mid\mathcal F_{j-1})=\hat q_j(v).
\end{equation*}
In particular, $\hat q_j(d_j)>0$ almost surely, even when
truncation introduces zero-mass tokens.

\paragraph{Conditional versus marginal proposals.}
The draft prefix need not determine the proposal used
by the verifier. Indeed, the tower property gives
\begin{equation}
\label{eq:app-marginal-proposal}
\begin{aligned}
 &\Pr(d_j=v\mid c,N,d_{<j})\\
 &\qquad=\mathbb E[\hat q_j(v)\mid c,N,d_{<j}],
\end{aligned}
\end{equation}
which need not equal $\hat q_j(v)$ itself. To see this, consider
$J=W=2$ and $\mathcal V=\{a,b\}$, with
$q_1^{(1)}=(0.9,0.1)$, $q_1^{(2)}=(0.5,0.5)$, and
$q_2^{(e)}(v)=\mathbf 1\{v=u_1^{(e)}\}$. Let
$r=E_1(b)/E_1(a)$. For $x\geq0$, independence of the two
exponential variables implies
\[
    \Pr(r>x)=\int_0^\infty e^{-xt}e^{-t}\,\mathrm dt
             =\frac{1}{1+x}.
\]
Up to null ties, $u_1^{(2)}=a$ if and only if $r>1/9$, and $d_1=a$ if and only if $r>1$. 
Conditional on $d_1=b$,
\[
    \Pr(u_1^{(2)}=a\mid d_1=b)=\frac{0.9-0.5}{0.5}=0.8.
\]
Thus $\hat q_2$ is the point mass at $a$ with conditional
probability $0.8$ and at $b$ otherwise, while
$\Pr(d_2=a\mid c,N,d_1=b)=0.8$.
The token-prefix conditional in Eq.~\eqref{eq:proposal}
therefore need not coincide with the proposal used for
verification. Equation~\eqref{eq:conditional} captures
this proposal through the underlying causal noise history.

\paragraph{Triangular formulation.}
Given positive noise vectors, Eq.~\eqref{eq:triangular} uniquely
specifies a continuation by forward substitution under fixed
tie-breaking. For independent exponential noise, let $Z$ denote
this continuation. Since $Z_{<j}$ is measurable with respect to
$\sigma(c,N,E_{<j})$, Lemma~\ref{lem:race} and the tower
property give
\[
    \Pr(Z_j=v\mid c,N,Z_{<j})=p_N(v\mid c,Z_{<j}).
\]
The chain rule therefore yields the target autoregressive law.
Moreover, if the final CPD proposals satisfy $\hat q_j=p_j$ for
all $j$ along their own drafts, then $d_j=\mathcal A(p_j,E_j)$
satisfies the same triangular system. By uniqueness, $D$ is
the target continuation under the same noise, and all drafts
are accepted by either verifier (for Block Verification, the
weights defined in Eq.~\eqref{eq:app-bv-weights} are all one).
This is a statement about exact conditional prediction, not a
convergence guarantee for stateful refinement.

\paragraph{Greedy decoding as a special case.}
Setting $E_j\equiv\mathbf 1$ for all $j$ reduces Eq.~\eqref{eq:cpd}
to the greedy feedback rule
\[
    u_j^{(e+1)}=\arg\max_{v\in\mathcal V}q_j^{(e)}(v).
\]
Under identical initialization, auxiliary randomness, schedules,
and tie-breaking, CPD and the original greedy drafter start
with the same inputs and latent states. If these coincide at
the start of round $e$, the same $\textsc{Refine}_e$ produces
identical states and readouts, and greedy selection gives the
same inputs for round $e+1$. Induction establishes equality
of both token and latent-state trajectories, including the
final greedy drafts. CPD thus recovers greedy parallel
refinement as its constant-noise special case. Greedy target
verification then reproduces autoregressive greedy decoding.
The stochastic exactness result instead assumes exponential
noise; for deterministic drafts under a stochastic target,
the actual proposal is a point mass at the selected token.

\subsection{Noise causality of recurrent refinement}
\label{app:causality}
\label{app:proof-causal}

\begin{proof}[Proof of Proposition~\ref{prop:causal}]
Recall that slot $0$ contains the fixed anchor $u_0^{(e)}=x_L$,
and slot $j-1$ produces the proposal for draft position $j$.
In the looped models considered here, the prelude, shared
recurrent core, and coda are position-causal.
Repeated applications of the shared core extend computation
along the depth dimension without introducing dependencies
on subsequent positions.
Under the assumptions of Proposition~\ref{prop:causal}, the
state update at slot $i$ and the readout at $i<W$ admit
measurable representations
\begin{equation}
\label{eq:slot-causal}
\begin{aligned}
 s_i^{(e)}&=\Phi_{e,i}(u_{0:i}^{(e)},s_{0:i}^{(e-1)},\kappa),\\
 q_{i+1}^{(e)}&=\Psi_{e,i}(u_{0:i}^{(e)},s_{0:i}^{(e-1)},\kappa),
\end{aligned}
\end{equation}
where $\kappa$ is an $\mathcal F_0$-measurable context including
any inherited caches and auxiliary randomness. The first
identity applies to $i=0,\ldots,W$ and the second to
$i=0,\ldots,W-1$. The fixed schedule, including any state
carrying or resetting, is absorbed into the maps.

We establish the invariant
\begin{equation}
\label{eq:slot-invariant}
 u_i^{(e)},s_i^{(e-1)}\text{ are }\mathcal F_i\text{-measurable}
 \quad (i=0,\ldots,W)
\end{equation}
by induction on $e$. At $e=1$, it follows from the
$\mathcal F_0$-measurability of $\textsc{Init}(c)$.
Assume Eq.~\eqref{eq:slot-invariant} holds at round $e$.
Since $\mathcal F_h\subseteq\mathcal F_i$ for $h\leq i$, all
arguments in Eq.~\eqref{eq:slot-causal} are
$\mathcal F_i$-measurable. Hence $s_i^{(e)}$ is
$\mathcal F_i$-measurable, and $q_j^{(e)}$, read from slot $j-1$,
is $\mathcal F_{j-1}$-measurable. The update
\[
    u_j^{(e+1)}=\mathcal A(q_j^{(e)},E_j)
\]
is then $\mathcal F_j$-measurable, while the anchor remains
$\mathcal F_0$-measurable. This proves the invariant at $e+1$.

At the final round, $\hat q_j=q_j^{(J)}$ is
$\mathcal F_{j-1}$-measurable and
$d_j=u_j^{(J+1)}=\mathcal A(\hat q_j,E_j)$. This is precisely
Definition~\ref{def:causality}. The induction holds for any
fixed $W,J$, independently of the convergence of tokens or
latent states.
\end{proof}

\subsection{Lossless speculative decoding}
\label{app:proof-exact}

We prove Theorem~\ref{thm:exact} for a general noise-causal
drafter. The proof establishes a common local identity for
token-level and block-level verification, then composes
speculative blocks without conditioning on their final lengths.

\subsubsection{A criterion for block validity}

A block commits $X_{1:K+1}=(d_{1:K},C)$, where $C$ denotes the
correction or bonus token and $\tau=K+1$. For notational
convenience, extend $X$ after the block by target autoregressive
sampling with fresh randomness. The block is \emph{valid} if
this extended sequence has the target law conditional on
$\mathcal F_0$. We will use the conditional prefix-extension
identity
\begin{equation}
\label{eq:app-extension}
\begin{aligned}
 &\Pr(K\geq i,X_{i+1}=v\mid\mathcal F_i)\\
 &\qquad=\Pr(K\geq i\mid\mathcal F_i)\,p_{i+1}(v),
\end{aligned}
\end{equation}
for $i=0,\ldots,W$ and $v\in\mathcal V$. On $K\geq i$, the
first $i$ committed tokens equal $d_{1:i}$. The identity
concerns the next output at a reached position, not the law
of a block conditional on its final length.

\begin{lemma}[Block validity]
\label{lem:recursion}
If Eq.~\eqref{eq:app-extension} holds for all $i=0,\ldots,W$,
then the block followed by target autoregressive sampling has
the target sequence distribution conditional on $\mathcal F_0$.
\end{lemma}

\begin{proof}
For any prefix $v_{1:k}$, define the continuing mass and
exit mass by
\begin{equation}
\label{eq:masses}
\begin{aligned}
 \mu_k(v_{1:k})
 &=\Pr(K\geq k,d_{1:k}=v_{1:k}\mid\mathcal F_0),\\
 \nu_k(v_{1:k+1})
 &=\Pr(K=k,d_{1:k}=v_{1:k},\\[-2pt]
 &\hspace{2.6em}X_{k+1}=v_{k+1}\mid\mathcal F_0),
\end{aligned}
\end{equation}
where $\mu_0=1$, and $\mu_k=\nu_k=0$ for $k>W$. For $k\leq W$,
let $G_k=\{d_{1:k}=v_{1:k}\}\in\mathcal F_k$. Multiplying
Eq.~\eqref{eq:app-extension} by $\mathbf 1_{G_k}$, taking
conditional expectations given $\mathcal F_0$, and using
$p_{k+1}(v)=p(v\mid c,v_{1:k})$ on $G_k$ yields
\begin{equation}
\label{eq:prefix-recursion}
\begin{aligned}
 &\mu_{k+1}(v_{1:k+1})+\nu_k(v_{1:k+1})\\
 &\qquad=p(v_{k+1}\mid c,v_{1:k})\,\mu_k(v_{1:k}).
\end{aligned}
\end{equation}
This also holds for $k>W$ by the zero-mass convention.

Write $p(v_{a:b}\mid c,v_{<a})$ for the product of target
conditionals from $a$ through $b$, equal to $1$ for an empty
suffix. For any $n\geq1$, partition the extended output
according to whether it remains in the block through $n$
accepted drafts or exits after $k<n$ drafts. Conditional on
$\mathcal F_0$, its probability at $v_{1:n}$ is
\begin{align*}
 &\Pr(X_{1:n}=v_{1:n}\mid\mathcal F_0)\\
 &\quad=\mu_n(v_{1:n})+\sum_{k=0}^{n-1}\nu_k(v_{1:k+1})\\
 &\hspace{6em}\cdot p(v_{k+2:n}\mid c,v_{1:k+1}).
\end{align*}
The autoregressive suffix factor follows from fresh target
sampling after exit. Substituting Eq.~\eqref{eq:prefix-recursion}
for $\nu_k$ makes the sum telescope to
$p(v_{1:n}\mid c)-\mu_n(v_{1:n})$, since $\mu_0=1$.
Thus $\Pr(X_{1:n}=v_{1:n}\mid\mathcal F_0)=p(v_{1:n}\mid c)$
for every finite prefix, establishing block validity.
\end{proof}

\subsubsection{Token-level verification}
\label{app:token}

\begin{proof}[Verification of Eq.~\eqref{eq:app-extension} for TokenV]
Use the standard rule in Eq.~\eqref{eq:acceptance}. Let
$\xi_1,\ldots,\xi_W$ be the independent acceptance uniforms
and set $\mathcal G_i=\mathcal F_i\vee\sigma(\xi_{1:i})$.
The event $\{K\geq i\}$ is $\mathcal G_i$-measurable since
the first $i$ tests depend only on these variables. 
For $i<W$, $E_{i+1}$ is independent of $\mathcal F_i$, and the verification randomness is independent of $\mathcal F_W$. 
Hence $E_{i+1}$ is independent of $\mathcal G_i$, and Lemma~\ref{lem:race} gives
\[
    \Pr(d_{i+1}=v\mid\mathcal G_i)=\hat q_{i+1}(v).
\]

On $K\geq i$, write $j=i+1$. The fresh acceptance uniform
assigns conditional accepted mass
\begin{align*}
 &\Pr(d_j=v,\ \xi_j\leq\alpha_j\mid\mathcal G_i)\\
 &\quad=\hat q_j(v)\min\{1,p_j(v)/\hat q_j(v)\}\\
 &\quad=\min\{\hat q_j(v),p_j(v)\},
\end{align*}
where the product is zero when $\hat q_j(v)=0$.
The conditional rejection probability is
\begin{equation}
\label{eq:app-token-rejection}
\begin{aligned}
 \mathrm{TV}(p_j,\hat q_j)
 &=1-\sum_{v\in\mathcal V}\min\{p_j(v),\hat q_j(v)\}\\
 &=\sum_{v\in\mathcal V}[p_j(v)-\hat q_j(v)]_+.
\end{aligned}
\end{equation}
The correction is drawn from the normalized positive part
of $p_j-\hat q_j$ with independent randomness, contributing
probability mass $[p_j(v)-\hat q_j(v)]_+$.
Combining the accepted and correction masses yields
\[
    \min\{p_j(v),\hat q_j(v)\}
    +[p_j(v)-\hat q_j(v)]_+=p_j(v).
\]
When $p_j=\hat q_j$, rejection has probability zero and
no correction is needed.
For $i=W$, the bonus token on $K=W$ has law $p_{W+1}$.
Consequently, for all $i$,
\begin{align*}
 &\Pr(K\geq i,X_{i+1}=v\mid\mathcal G_i)\\
 &\qquad=\mathbf 1\{K\geq i\}\,p_{i+1}(v).
\end{align*}
Taking the conditional expectation given $\mathcal F_i$ proves
Eq.~\eqref{eq:app-extension}, since $p_{i+1}$ is
$\mathcal F_i$-measurable.
\end{proof}

\subsubsection{Block-level verification}
\label{app:bv}

We adopt the Block Verification rule of~\citet{sun2025block},
with survival weights
\begin{equation}
\label{eq:app-bv-weights}
    w_0=1,\qquad
    w_i=\min\left\{1,w_{i-1}\frac{p_i(d_i)}{\hat q_i(d_i)}\right\},
\end{equation}
for $i=1,\ldots,W$. Define for $0\leq i<W$ the residual mass
and test probability
\begin{equation}
\label{eq:app-bv-mass}
\begin{aligned}
 S_i&=\sum_{v\in\mathcal V}[w_ip_{i+1}(v)-\hat q_{i+1}(v)]_+,\\
 h_i&=\begin{cases}
        S_i/(S_i+1-w_i),&w_i<1,\\
        1,&w_i=1,
      \end{cases}
\end{aligned}
\end{equation}
and set $h_W=w_W$. Given independent uniforms
$\xi_1,\ldots,\xi_W$, the accepted prefix length is
determined by the maximal index satisfying the
acceptance criterion:
\begin{equation*}
 K=\max\bigl(\{0\}\cup\{i:1\leq i\leq W,\ \xi_i\leq h_i\}\bigr).
\end{equation*}
If $K<W$, it draws the correction from
\begin{equation}
\label{eq:app-bv-residual}
    r_K(v)=\frac{[w_Kp_{K+1}(v)-\hat q_{K+1}(v)]_+}{S_K};
\end{equation}
otherwise it draws a bonus from $p_{W+1}$. All likelihood
ratios at sampled tokens are defined almost surely by
Eq.~\eqref{eq:conditional}. The proof below shows that a
zero-mass residual is never used with positive probability.

\begin{proof}[Verification of Eq.~\eqref{eq:app-extension} for BlockV]
By noise causality, $p_{i+1}$ and $\hat q_{i+1}$ are
$\mathcal F_i$-measurable for $i<W$. The weight $w_i$ is
$\mathcal F_i$-measurable by its recursion, and so are $S_i$
and $h_i$; $h_W$ is $\mathcal F_W$-measurable. We first establish
\begin{equation}
\label{eq:app-bv-survival}
    \Pr(K\geq i\mid\mathcal F_i)=w_i,
    \qquad i=0,\ldots,W.
\end{equation}
The cases $i=0$ and $i=W$ follow from $K\geq0$ and the terminal
test, respectively. For $1\leq i<W$, suppose the identity
holds at $i+1$. Since the test at $i$ uses an independent
uniform and later tests depend only on $\mathcal F_W$ and
$\xi_{i+1:W}$, backward induction gives
\begin{align*}
 &\Pr(K\geq i\mid\mathcal F_i)\\
 &\quad=h_i+(1-h_i)\Pr(K\geq i+1\mid\mathcal F_i)\\
 &\quad=h_i+(1-h_i)\mathbb E[w_{i+1}\mid\mathcal F_i].
\end{align*}
By Eq.~\eqref{eq:conditional}, for every $0\leq i<W$ and $v$,
\begin{equation}
\label{eq:bv-step}
\begin{aligned}
 &\mathbb E[\mathbf 1\{d_{i+1}=v\}w_{i+1}\mid\mathcal F_i]\\
 &\qquad=\min\{\hat q_{i+1}(v),w_ip_{i+1}(v)\},
\end{aligned}
\end{equation}
including zero-proposal-mass tokens. Summing over $v$ yields
\begin{equation}
\label{eq:app-bv-mean}
    \mathbb E[w_{i+1}\mid\mathcal F_i]=w_i-S_i.
\end{equation}
Substitution of $h_i$ and Eq.~\eqref{eq:app-bv-mean} gives
$h_i+(1-h_i)(w_i-S_i)=w_i$ for $w_i<1$; when $w_i=1$,
$h_i=1$ and the result holds directly. This completes the
backward induction.

For $0\leq i<W$, the survival identity and the tower
property give the conditional exit mass
\begin{equation}
\label{eq:app-bv-rejection}
\begin{aligned}
 \Pr(K=i\mid\mathcal F_i)
 &=w_i-\mathbb E[w_{i+1}\mid\mathcal F_i]\\
 &=S_i.
\end{aligned}
\end{equation}
Thus a residual with $S_i=0$ is selected with probability zero.
Likewise, conditioning on $\mathcal F_{i+1}$ and applying
Eq.~\eqref{eq:bv-step} yields
\begin{align*}
 &\Pr(K\geq i+1,d_{i+1}=v\mid\mathcal F_i)\\
 &\quad=\mathbb E[\mathbf 1\{d_{i+1}=v\}w_{i+1}\mid\mathcal F_i]\\
 &\quad=\min\{\hat q_{i+1}(v),w_ip_{i+1}(v)\}.
\end{align*}
On $K\geq i$, the next committed token is the draft if
$K\geq i+1$ and the correction if $K=i$. The correction uses
fresh randomness and the $\mathcal F_i$-measurable residual
$r_i$. Hence
\begin{align*}
 &\Pr(K\geq i,X_{i+1}=v\mid\mathcal F_i)\\
 &\quad=\min\{\hat q_{i+1}(v),w_ip_{i+1}(v)\}+S_i r_i(v)\\
 &\quad=\min\{\hat q_{i+1}(v),w_ip_{i+1}(v)\}\\
 &\qquad\quad+[w_ip_{i+1}(v)-\hat q_{i+1}(v)]_+\\
 &\quad=w_ip_{i+1}(v),
\end{align*}
where the residual contribution is zero if $S_i=0$.
At $i=W$, bonus sampling gives the same identity with
$w_Wp_{W+1}(v)$. Together with Eq.~\eqref{eq:app-bv-survival},
this proves Eq.~\eqref{eq:app-extension}. Unlike TokenV, BlockV
may determine its accepted prefix using later drafts; the
argument relies on conditional survival weights rather than
adapted acceptance events.
\end{proof}

\subsubsection{Composition of speculative blocks}
\label{app:end-to-end}

\begin{proof}[Proof of Theorem~\ref{thm:exact}]
By Lemma~\ref{lem:recursion} and the preceding identities,
either verifier produces a valid block conditional on its
initial $\sigma$-algebra. To compose blocks, fix $(c_0,N)$
and let $Y$ be the sequence generated by speculative decoding.
Write $n_b$ for the number of tokens committed by its first
$b$ blocks, with $n_0=0$, and let
$c^{(b)}=(c_0,Y_{1:n_b})$ be the corresponding prefix.
At block $b+1$, $\mathcal F_0^{(b+1)}=\sigma(c^{(b)},N,B_{b+1})$
contains the preceding computational history and thus determines
$n_b$ and $Y_{1:n_b}$. Fresh block randomness ensures that
block validity applies conditionally on this history.

For $b\geq0$, define a hybrid sequence $Y^{[b]}$ that uses
the first $b$ speculative blocks of $Y$ and then continues
with the target autoregressive sampler using independent
randomness. Thus $Y^{[0]}$ is ordinary autoregressive sampling.
Compare $Y^{[b]}$ and $Y^{[b+1]}$ conditional on
$\mathcal F_0^{(b+1)}$. Their first $n_b$ tokens coincide.
After that prefix, the former samples autoregressively,
whereas the latter executes one additional speculative block
followed by autoregressive sampling. Block validity implies
that these conditional continuation laws agree. In particular,
for any finite horizon $T$, if $n_b\geq T$ the first $T$ tokens
already coincide; if $n_b<T$, the remaining $T-n_b$ tokens
have the same conditional law. Marginalization therefore gives
\[
    Y_{1:T}^{[b+1]}\overset{d}{=}Y_{1:T}^{[b]}
    \quad\text{conditional on }(c_0,N).
\]
Induction over $b$ gives the target law for every hybrid.
Since each speculative block commits at least one token,
$n_T\geq T$, and the first $T$ tokens of $Y^{[T]}$ coincide
with $Y_{1:T}$. Hence
\begin{equation}
\label{eq:app-end-to-end}
 P_{\mathrm{SD}}(y_{1:T}\mid c_0,N)
 =\prod_{t=1}^T p_N(y_t\mid c_0,y_{<t}),
\end{equation}
which proves Eq.~\eqref{eq:distributional-exactness}.
Averaging over the prescribed distribution of $N$ gives
unconditional exactness when reference autoregressive decoding
uses the same initialization law. Applying the same
output-dependent termination rule (e.g., first EOS or a length
limit) to the two sequence laws preserves equality of the
corresponding stopped sequences; equivalently, one may extend
the target law beyond termination and then truncate both
sequences.
\end{proof}

By Proposition~\ref{prop:causal}, Theorem~\ref{thm:exact} applies to CPD for every fixed refinement budget. 
The guarantee concerns the complete generation procedure, rather than equality of the proposal and target distributions or convergence of refinement.
Numerical discrepancies in target evaluation or cache handling
are outside the exact-arithmetic guarantee.

\subsection{Trajectory coherence and verification discrepancy}
\label{app:coherence}

Recall the refined trajectory $U=u_{1:W}^{(J)}$ and the sampled trajectory $D=d_{1:W}$ from Section~\ref{sec:mismatch}. 
Under CPD, $D=u_{1:W}^{(J+1)}$ by Eq.~\eqref{eq:cpd-trajectories}.
Under independent resampling, conditioning on the refinement trace $\mathcal T$ fixes $U$ and $\hat q_{1:W}$. Conditional independence of the final draws gives
\begin{align*}
 \Pr(L_{\mathrm{coh}}\geq\ell\mid\mathcal T)
 &=\Pr(D_{1:\ell}=U_{1:\ell}\mid\mathcal T)\\
 &=\prod_{j=1}^{\ell}\hat q_j(U_j),
\end{align*}
which is Eq.~\eqref{eq:coherence-survival}.

Under CPD, for $J>1$, Eq.~\eqref{eq:cpd} implies
\begin{align*}
 U_j&=\mathcal A(q_j^{(J-1)},E_j),\\
 D_j&=\mathcal A(q_j^{(J)},E_j).
\end{align*}
The same deterministic selection rule and noise therefore give
$U_j=D_j$ whenever $q_j^{(J-1)}=q_j^{(J)}$, establishing
Eq.~\eqref{eq:coherent-stability}. The qualification $J>1$
is needed because at $J=1$ the input trajectory comes from
$\textsc{Init}$ rather than a previous noise-parameterized update.

For either drafting procedure, the triangle and reverse triangle
inequalities for total variation yield
\[
 |\delta_j-\Delta_j|\leq\mathrm{TV}(p_j,\hat q_j)
                      \leq\delta_j+\Delta_j,
\]
with $\delta_j=\mathrm{TV}(p_j^U,\hat q_j)$ and
$\Delta_j=\mathrm{TV}(p_j,p_j^U)$ as in
Eq.~\eqref{eq:tv-decomposition}. If $j-1\leq L_{\mathrm{coh}}$,
the two prefixes coincide, so $p_j=p_j^U$ and $\Delta_j=0$.
In particular, whenever the final CPD update leaves the token
trajectory unchanged, $U=D$ and $L_{\mathrm{coh}}=W$; the
verification discrepancy reduces to $\delta_j$ at every draft
position. These properties concern final-round input--output
coherence, not convergence of the full latent-state dynamics.

\subsection{Predictive fidelity alone is insufficient}
\label{app:toy}

\begin{proof}[Proof of Proposition~\ref{prop:toy}]
Consider the target in Eq.~\eqref{eq:toy-target}. Let $a$ be
the first symbol selected by the common greedy tie-breaking
rule. A converged greedy refinement yields $(a,\ldots,a)$.
Under greedy target verification, all $W$ drafts are accepted
and a bonus is emitted, giving $\tau_{\mathrm{greedy}}=W+1$.
Equivalently, this is token-level verification with point-mass
proposals and greedy point-mass target conditionals.

For independent resampling, let $U$ be an arbitrary refined
trajectory. Exact prediction along $U$ makes $\hat q_1$
uniform over the $m$ symbols and $\hat q_j$ a point mass
at $U_1$ for every $j>1$. The first draft is always accepted
since $\hat q_1=p_1$. If $d_1=U_1$, all remaining drafts
are accepted and $\tau=W+1$. Otherwise, $p_2(U_1)=0$,
so the second draft is rejected and a correction is emitted,
giving $\tau=2$. Conditional on the refinement trace,
$\Pr(d_1=U_1\mid\mathcal T)=1/m$. Hence,
\[
 \mathbb E[\tau_{\mathrm{ind}}]
 =\frac{W+1}{m}+2\left(1-\frac1m\right)
 =2+\frac{W-1}{m}.
\]
For fully coherent sampling, $U=D$, and exact prediction
along $U$ implies $\hat q_j=p_j$ for all $j$. Every draft
is accepted, so $\tau_{\mathrm{coh}}=W+1$.
\end{proof}

\paragraph{CPD in the idealized construction.}
Here the first proposal is uniform in every round, so the
shared noise $E_1$ selects the same first token throughout.
After the first update, exact predictions at all subsequent
positions are point masses at that token. Thus CPD has
$\hat q_j=p_j$ along its own drafts for $J\geq2$ and attains
$\tau=W+1$ with either verifier. This is specific to the
target in Eq.~\eqref{eq:toy-target}; it does not establish a
general convergence rate for recurrent refinement.

\subsection{Prefix survival and committed length}
\label{app:hazard}

Under token-level verification, Eq.~\eqref{eq:app-token-rejection}
gives the rejection probability conditional on the available
history at a reached position. Taking the expectation over that
history conditional on $K\geq j-1$ gives
\[
 \varepsilon_j=\mathbb E\big[
      \mathrm{TV}(p_j,\hat q_j)\mid K\geq j-1\big].
\]
Consequently, $\Pr(K\geq j\mid K\geq j-1)=1-\varepsilon_j$
whenever the conditioning event has positive probability.
The chain rule for the nested survival events yields
\[
    \Pr(K\geq\ell)=\prod_{j=1}^{\ell}(1-\varepsilon_j).
\]
Applying the tail-sum identity to $\tau=K+1$ proves
Eq.~\eqref{eq:acceptance-length}:
\[
    \mathbb E[\tau]=1+\sum_{\ell=1}^{W}
                       \prod_{j=1}^{\ell}(1-\varepsilon_j).
\]
Hazards following a zero-probability survival event may be
defined arbitrarily, since the corresponding products already
vanish. This identity does not assume independent acceptance
events and applies to TokenV, not the joint prefix selection
of BlockV.

\paragraph{Coupling with target sampling.}
An alternative to rejection-based verification is to couple
draft and target sampling through shared
noise~\citep{daliri2025coupling}.
With randomness indexed by absolute token position,
this enables drafter-invariant generation, but its
token-level agreement probability cannot exceed that of
maximal coupling through standard rejection sampling.
CPD instead confines noise coupling to recurrent refinement,
retaining the existing verification mechanism.

\subsection{Adaptive Refinement}
\label{app:adaptive}

The fixed refinement budget in Proposition~\ref{prop:causal}
is sufficient, but not necessary, for noise causality.
An adaptive selection of refinement rounds remains valid
if the selected round $T_j$ is $\mathcal F_{j-1}$-measurable
and subsequent updates preserve positional causality.
In this case,
\[
    \hat q_j=q_j^{(T_j)}
\]
remains $\mathcal F_{j-1}$-measurable, and
$d_j=\mathcal A(\hat q_j,E_j)$ satisfies
Definition~\ref{def:causality}.
By contrast, stopping or freezing decisions that depend on
current or subsequent sampling noise may invalidate this
condition, even when individual refinement updates are causal.

\section{Additional Results}
\label{app:results}

\subsection{Generation Quality}
\label{app:quality}

\paragraph{Task accuracy.}
CPD maintains task accuracy comparable to autoregressive sampling across models and benchmarks, under both token-level and block-level verification (Table~\ref{tab:acc}).

\begin{table*}[htbp]
\caption{\textbf{Task accuracy under stochastic decoding} (temperature~1.0, top-$p$~0.7).
All methods within each column are evaluated on the same problems against a shared autoregressive reference. Accuracy is reported in percentages.
}
\label{tab:acc}
\centering
\setlength{\tabcolsep}{4pt}
\resizebox{0.9\textwidth}{!}{%
\begin{tabular}{@{}l*{11}{c}@{}}
\toprule
\multirow{2}{*}{\textbf{Method}} & \multicolumn{3}{c}{$\mathtt{Recurrent~Llama~3.2}$} & \multicolumn{3}{c}{$\mathtt{Recurrent~TinyLlama}$} & \multicolumn{2}{c}{{\fontfamily{cmtt}\selectfont Recurrent OLMo-2}} & \multicolumn{3}{c}{$\mathtt{Huginn~3.5B}$} \\
\cmidrule(lr){2-4}\cmidrule(lr){5-7}\cmidrule(lr){8-9}\cmidrule(l){10-12}
 & \textbf{GSM8K} & \textbf{MATH-500} & \textbf{BBH} & \textbf{GSM8K} & \textbf{MATH-500} & \textbf{BBH} & \textbf{GSM8K} & \textbf{MATH-500} & \textbf{GSM8K} & \textbf{MATH-500} & \textbf{BBH} \\
\midrule
Autoregressive & 47.4 & 15.4 & 37.2 & 39.0 & 15.0 & 32.3 & 45.1 & 16.6 & 22.6 & 8.6 & 32.0 \\
\midrule
\leftedgecolor{cpdrow}{DAS-Wave \textit{\footnotesize w.}$\mathtt{{CPD}}$} & \cellcolor{cpdrow}49.2 & \cellcolor{cpdrow}15.8 & \cellcolor{cpdrow}37.8 & \cellcolor{cpdrow}39.3 & \cellcolor{cpdrow}18.6 & \cellcolor{cpdrow}32.7 & \cellcolor{cpdrow}45.3 & \cellcolor{cpdrow}19.6 & \cellcolor{cpdrow}22.7 & \cellcolor{cpdrow}8.0 & \rightedgecolor{cpdrow}{32.2} \\
\leftedgecolor{cpdrow}{\quad with block verification} & \cellcolor{cpdrow}49.1 & \cellcolor{cpdrow}15.4 & \cellcolor{cpdrow}36.7 & \cellcolor{cpdrow}38.7 & \cellcolor{cpdrow}16.0 & \cellcolor{cpdrow}32.6 & \cellcolor{cpdrow}45.8 & \cellcolor{cpdrow}18.8 & \cellcolor{cpdrow}21.7 & \cellcolor{cpdrow}8.2 & \rightedgecolor{cpdrow}{34.5} \\
\leftedgecolor{cpdrow}{Floodgates \textit{\footnotesize w.}$\mathtt{{CPD}}$} & \cellcolor{cpdrow}49.1 & \cellcolor{cpdrow}15.4 & \cellcolor{cpdrow}36.9 & \cellcolor{cpdrow}40.0 & \cellcolor{cpdrow}13.6 & \cellcolor{cpdrow}33.7 & \cellcolor{cpdrow} - & \cellcolor{cpdrow} - & \cellcolor{cpdrow}22.7 & \cellcolor{cpdrow}9.6 & \rightedgecolor{cpdrow}{33.6} \\
\bottomrule
\end{tabular}
}
\end{table*}

\subsection{Second Sampling Seed}
\label{app:seed}

We repeat the primary configuration with a second sampling seed for DAS-Wave and Floodgates, with and
without CPD, on every benchmark of Tables~\ref{tab:main} and~\ref{tab:main-olmo} (BBH: every eighth
problem), against the autoregressive runs of the first seed.
Results are presented in Tables~\ref{tab:seed} and~\ref{tab:seed-olmo}.

\begin{table*}[htbp]
\caption{\textbf{Decoding performance under a second sampling seed.}
Percentages indicate throughput gains from CPD over the corresponding drafter.
BBH uses every eighth problem (814 problems).
}
\label{tab:seed}
\centering
\setlength{\tabcolsep}{4pt}
\resizebox{0.9\textwidth}{!}{%
\begin{tabular}{@{}cl*{5}{cc}@{}}
\toprule
\multirow{2}{*}{\textbf{Model}} & \multirow{2}{*}{\textbf{Method}} & \multicolumn{2}{c}{\textbf{GSM8K}} & \multicolumn{2}{c}{\textbf{MATH-500}} & \multicolumn{2}{c}{\textbf{HumanEval+}} & \multicolumn{2}{c}{\textbf{MBPP+}} & \multicolumn{2}{c}{\textbf{BBH}} \\
\cmidrule(lr){3-4}\cmidrule(lr){5-6}\cmidrule(lr){7-8}\cmidrule(lr){9-10}\cmidrule(l){11-12}
 &  & Speedup & $\tau$ & Speedup & $\tau$ & Speedup & $\tau$ & Speedup & $\tau$ & Speedup & $\tau$ \\
\midrule
\multicolumn{12}{c}{\boldmath $\mathtt{T=1.0}$, $\,\mathtt{p=0.7}$} \\
\midrule
\multirow{4}{*}{\rotatebox[origin=c]{90}{\shortstack{$\mathtt{Recurrent}$\\$\mathtt{Llama~3.2}$}}} & DAS-Wave & 2.36 & 9.2 & 3.58 & 14.3 & 4.00 & 15.7 & 3.37 & 13.2 & 4.62 & 18.5 \\
 & \cellcolor{cpdrow}DAS-Wave \textit{\footnotesize w.}$\mathtt{{CPD}}$ & \cellcolor{cpdrow}4.00\gain{70} & \cellcolor{cpdrow}17.5 & \cellcolor{cpdrow}4.76\gain{33} & \cellcolor{cpdrow}21.2 & \cellcolor{cpdrow}4.85\gain{21} & \cellcolor{cpdrow}21.3 & \cellcolor{cpdrow}4.61\gain{37} & \cellcolor{cpdrow}20.2 & \cellcolor{cpdrow}5.03\gain{9} & \rightedgecolor{cpdrow}{22.3} \\
 & Floodgates & 2.34 & 9.6 & 3.51 & 14.6 & 4.10 & 16.8 & 3.80 & 15.5 & 5.01 & 20.9 \\
 & \cellcolor{cpdrow}Floodgates \textit{\footnotesize w.}$\mathtt{{CPD}}$ & \cellcolor{cpdrow}4.20\gain{80} & \cellcolor{cpdrow}19.1 & \cellcolor{cpdrow}5.32\gain{51} & \cellcolor{cpdrow}24.5 & \cellcolor{cpdrow}5.57\gain{36} & \cellcolor{cpdrow}25.3 & \cellcolor{cpdrow}5.04\gain{33} & \cellcolor{cpdrow}22.9 & \cellcolor{cpdrow}5.71\gain{14} & \rightedgecolor{cpdrow}{26.3} \\
\midrule
\multirow{4}{*}{\rotatebox[origin=c]{90}{\shortstack{$\mathtt{Recurrent}$\\$\mathtt{TinyLlama}$}}} & DAS-Wave & 3.22 & 10.1 & 4.26 & 13.6 & 5.02 & 15.8 & 4.61 & 14.5 & 5.56 & 17.9 \\
 & \cellcolor{cpdrow}DAS-Wave \textit{\footnotesize w.}$\mathtt{{CPD}}$ & \cellcolor{cpdrow}5.35\gain{66} & \cellcolor{cpdrow}18.1 & \cellcolor{cpdrow}6.12\gain{44} & \cellcolor{cpdrow}20.9 & \cellcolor{cpdrow}6.06\gain{21} & \cellcolor{cpdrow}20.5 & \cellcolor{cpdrow}5.78\gain{26} & \cellcolor{cpdrow}19.6 & \cellcolor{cpdrow}6.26\gain{13} & \rightedgecolor{cpdrow}{21.5} \\
 & Floodgates & 3.22 & 10.7 & 4.26 & 14.2 & 5.09 & 16.9 & 4.43 & 14.6 & 5.68 & 19.2 \\
 & \cellcolor{cpdrow}Floodgates \textit{\footnotesize w.}$\mathtt{{CPD}}$ & \cellcolor{cpdrow}5.75\gain{79} & \cellcolor{cpdrow}20.4 & \cellcolor{cpdrow}6.70\gain{57} & \cellcolor{cpdrow}24.0 & \cellcolor{cpdrow}6.75\gain{33} & \cellcolor{cpdrow}23.9 & \cellcolor{cpdrow}6.29\gain{42} & \cellcolor{cpdrow}22.4 & \cellcolor{cpdrow}6.85\gain{21} & \rightedgecolor{cpdrow}{24.7} \\
\midrule
\multirow{4}{*}{\rotatebox[origin=c]{90}{\shortstack{$\mathtt{Huginn}$\\$\mathtt{3.5B}$}}} & DAS-Wave & 2.08 & 9.4 & 3.25 & 14.8 & 3.85 & 17.4 & 2.52 & 11.4 & 3.77 & 17.3 \\
 & \cellcolor{cpdrow}DAS-Wave \textit{\footnotesize w.}$\mathtt{{CPD}}$ & \cellcolor{cpdrow}3.47\gain{67} & \cellcolor{cpdrow}16.0 & \cellcolor{cpdrow}4.41\gain{36} & \cellcolor{cpdrow}20.5 & \cellcolor{cpdrow}4.64\gain{21} & \cellcolor{cpdrow}21.5 & \cellcolor{cpdrow}3.85\gain{53} & \cellcolor{cpdrow}17.8 & \cellcolor{cpdrow}4.45\gain{18} & \rightedgecolor{cpdrow}{20.9} \\
 & Floodgates & 2.13 & 9.8 & 3.39 & 15.6 & 4.35 & 20.0 & 2.53 & 11.6 & 4.14 & 19.4 \\
 & \cellcolor{cpdrow}Floodgates \textit{\footnotesize w.}$\mathtt{{CPD}}$ & \cellcolor{cpdrow}3.65\gain{71} & \cellcolor{cpdrow}17.2 & \cellcolor{cpdrow}5.09\gain{50} & \cellcolor{cpdrow}24.1 & \cellcolor{cpdrow}5.20\gain{20} & \cellcolor{cpdrow}24.5 & \cellcolor{cpdrow}4.12\gain{63} & \cellcolor{cpdrow}19.3 & \cellcolor{cpdrow}4.89\gain{18} & \rightedgecolor{cpdrow}{23.3} \\
\bottomrule
\end{tabular}
}
\end{table*}
\begin{table}[htbp]
\caption{\textbf{Decoding performance on Recurrent OLMo-2 under a second sampling seed.}
Notation as in Table~\ref{tab:seed}.
}
\label{tab:seed-olmo}
\centering
\small
\setlength{\tabcolsep}{4pt}
\begin{tabular}{@{}l*{3}{cc}@{}}
\toprule
\multirow{2}{*}{\textbf{Method}} & \multicolumn{2}{c}{\textbf{GSM8K}} & \multicolumn{2}{c}{\textbf{HumanEval+}} & \multicolumn{2}{c}{\textbf{MBPP+}} \\
\cmidrule(lr){2-3}\cmidrule(lr){4-5}\cmidrule(l){6-7}
 & Speedup & $\tau$ & Speedup & $\tau$ & Speedup & $\tau$ \\
\midrule
\multicolumn{7}{c}{\boldmath $\mathtt{T=1.0}$, $\,\mathtt{p=0.7}$} \\
\midrule
DAS-Wave & 2.74 & 10.4 & 3.79 & 14.2 & 4.14 & 15.5 \\
\leftedgecolor{cpdrow}{DAS-Wave \textit{\footnotesize w.}$\mathtt{{CPD}}$} & \cellcolor{cpdrow}4.61\gain{68} & \cellcolor{cpdrow}19.0 & \cellcolor{cpdrow}5.17\gain{36} & \cellcolor{cpdrow}21.2 & \cellcolor{cpdrow}5.16\gain{25} & \rightedgecolor{cpdrow}{21.2} \\
\bottomrule
\end{tabular}
\end{table}

\subsection{Additional Sampling Configurations}
\label{app:settings}

Table~\ref{tab:settings} complements the analysis in
Section~\ref{sec:stochasticity}.
CPD consistently improves throughput and committed length
across all evaluated sampling configurations, with
particularly pronounced gains under more stochastic decoding.

\definecolor{cpdrow}{RGB}{232,239,252}
\definecolor{nagray}{gray}{0.95}
\definecolor{gainred}{RGB}{204,0,0}
\providecommand{\rightedgecolor}[2]{\multicolumn{1}{>{\columncolor{#1}[\tabcolsep][0pt]}c@{}}{#2}}
\providecommand{\leftedgecolor}[2]{\multicolumn{1}{@{}>{\columncolor{#1}[0pt][\tabcolsep]}l}{#2}}
\providecommand{\gain}[1]{\,{\scriptsize\textbf{{\textcolor{gainred}{$+#1\%$}}}}}
\begin{table*}[htbp]
\caption{\textbf{Decoding performance across sampling configurations.}
Percentages indicate throughput gains over the corresponding
drafter without CPD.
}
\label{tab:settings}
\centering
\setlength{\tabcolsep}{4pt}
\resizebox{0.9\textwidth}{!}{%
\begin{tabular}{@{}cl*{5}{cc}@{}}
\toprule
\multirow{2}{*}{\textbf{Model}} & \multirow{2}{*}{\textbf{Method}} & \multicolumn{2}{c}{\textbf{GSM8K}} & \multicolumn{2}{c}{\textbf{MATH-500}} & \multicolumn{2}{c}{\textbf{HumanEval+}} & \multicolumn{2}{c}{\textbf{MBPP+}} & \multicolumn{2}{c}{\textbf{BBH}} \\
\cmidrule(lr){3-4}\cmidrule(lr){5-6}\cmidrule(lr){7-8}\cmidrule(lr){9-10}\cmidrule(l){11-12}
 &  & Speedup & $\tau$ & Speedup & $\tau$ & Speedup & $\tau$ & Speedup & $\tau$ & Speedup & $\tau$ \\
\midrule
\multicolumn{12}{c}{\boldmath $\mathtt{T=0.6}$, $\,\mathtt{p=0.95}$} \\
\midrule
\multirow{4}{*}{\rotatebox[origin=c]{90}{\shortstack{$\mathtt{Recurrent}$\\$\mathtt{Llama~3.2}$}}} & DAS-Wave & 2.68 & 10.6 & 3.77 & 15.1 & 4.36 & 17.2 & 3.64 & 14.3 & 4.85 & 19.5 \\
 & \cellcolor{cpdrow}DAS-Wave \textit{\footnotesize w.}$\mathtt{{CPD}}$ & \cellcolor{cpdrow}4.05\gain{51} & \cellcolor{cpdrow}17.8 & \cellcolor{cpdrow}4.90\gain{30} & \cellcolor{cpdrow}22.0 & \cellcolor{cpdrow}4.83\gain{11} & \cellcolor{cpdrow}21.2 & \cellcolor{cpdrow}4.52\gain{24} & \cellcolor{cpdrow}19.9 & \cellcolor{cpdrow}5.03\gain{4} & \rightedgecolor{cpdrow}{22.5} \\
 & Floodgates & 2.70 & 11.1 & 4.00 & 16.7 & 4.75 & 19.6 & 4.10 & 16.9 & 5.23 & 21.9 \\
 & \cellcolor{cpdrow}Floodgates \textit{\footnotesize w.}$\mathtt{{CPD}}$ & \cellcolor{cpdrow}4.33\gain{61} & \cellcolor{cpdrow}19.7 & \cellcolor{cpdrow}5.63\gain{41} & \cellcolor{cpdrow}26.2 & \cellcolor{cpdrow}5.63\gain{19} & \cellcolor{cpdrow}25.7 & \cellcolor{cpdrow}5.15\gain{26} & \cellcolor{cpdrow}23.5 & \cellcolor{cpdrow}5.62\gain{7} & \rightedgecolor{cpdrow}{26.0} \\
\midrule
\multirow{4}{*}{\rotatebox[origin=c]{90}{\shortstack{$\mathtt{Huginn}$\\$\mathtt{3.5B}$}}} & DAS-Wave & 2.43 & 11.0 & 3.31 & 15.1 & 4.26 & 19.2 & 2.94 & 13.3 & 4.06 & 18.6 \\
 & \cellcolor{cpdrow}DAS-Wave \textit{\footnotesize w.}$\mathtt{{CPD}}$ & \cellcolor{cpdrow}3.61\gain{48} & \cellcolor{cpdrow}16.7 & \cellcolor{cpdrow}4.55\gain{38} & \cellcolor{cpdrow}21.2 & \cellcolor{cpdrow}4.78\gain{12} & \cellcolor{cpdrow}22.0 & \cellcolor{cpdrow}3.96\gain{35} & \cellcolor{cpdrow}18.2 & \cellcolor{cpdrow}4.58\gain{13} & \rightedgecolor{cpdrow}{21.4} \\
 & Floodgates & 2.46 & 11.4 & 3.74 & 17.3 & 4.55 & 20.9 & 3.10 & 14.2 & 4.36 & 20.4 \\
 & \cellcolor{cpdrow}Floodgates \textit{\footnotesize w.}$\mathtt{{CPD}}$ & \cellcolor{cpdrow}3.79\gain{54} & \cellcolor{cpdrow}17.8 & \cellcolor{cpdrow}5.10\gain{36} & \cellcolor{cpdrow}24.2 & \cellcolor{cpdrow}5.31\gain{17} & \cellcolor{cpdrow}24.9 & \cellcolor{cpdrow}4.22\gain{36} & \cellcolor{cpdrow}19.7 & \cellcolor{cpdrow}5.02\gain{15} & \rightedgecolor{cpdrow}{23.9} \\
\midrule
\multicolumn{12}{c}{\boldmath $\mathtt{T=0.8}$, $\,\mathtt{p=0.9}$} \\
\midrule
\multirow{4}{*}{\rotatebox[origin=c]{90}{\shortstack{$\mathtt{Recurrent}$\\$\mathtt{Llama~3.2}$}}} & DAS-Wave & 2.24 & 8.8 & 3.22 & 12.8 & 4.05 & 15.9 & 3.25 & 12.7 & 4.57 & 18.2 \\
 & \cellcolor{cpdrow}DAS-Wave \textit{\footnotesize w.}$\mathtt{{CPD}}$ & \cellcolor{cpdrow}3.99\gain{78} & \cellcolor{cpdrow}17.4 & \cellcolor{cpdrow}4.74\gain{47} & \cellcolor{cpdrow}21.1 & \cellcolor{cpdrow}4.78\gain{18} & \cellcolor{cpdrow}20.8 & \cellcolor{cpdrow}4.57\gain{41} & \cellcolor{cpdrow}20.0 & \cellcolor{cpdrow}5.01\gain{10} & \rightedgecolor{cpdrow}{22.2} \\
 & Floodgates & 2.26 & 9.3 & 3.29 & 13.6 & 4.07 & 16.6 & 3.23 & 13.2 & 4.92 & 20.5 \\
 & \cellcolor{cpdrow}Floodgates \textit{\footnotesize w.}$\mathtt{{CPD}}$ & \cellcolor{cpdrow}4.25\gain{88} & \cellcolor{cpdrow}19.3 & \cellcolor{cpdrow}5.27\gain{60} & \cellcolor{cpdrow}24.2 & \cellcolor{cpdrow}5.33\gain{31} & \cellcolor{cpdrow}24.2 & \cellcolor{cpdrow}5.03\gain{56} & \cellcolor{cpdrow}22.9 & \cellcolor{cpdrow}5.66\gain{15} & \rightedgecolor{cpdrow}{26.1} \\
\midrule
\multirow{4}{*}{\rotatebox[origin=c]{90}{\shortstack{$\mathtt{Huginn}$\\$\mathtt{3.5B}$}}} & DAS-Wave & 2.01 & 9.1 & 3.10 & 14.2 & 3.73 & 17.0 & 2.48 & 11.3 & 3.79 & 17.4 \\
 & \cellcolor{cpdrow}DAS-Wave \textit{\footnotesize w.}$\mathtt{{CPD}}$ & \cellcolor{cpdrow}3.50\gain{74} & \cellcolor{cpdrow}16.2 & \cellcolor{cpdrow}4.20\gain{36} & \cellcolor{cpdrow}19.7 & \cellcolor{cpdrow}4.66\gain{25} & \cellcolor{cpdrow}21.6 & \cellcolor{cpdrow}3.78\gain{52} & \cellcolor{cpdrow}17.5 & \cellcolor{cpdrow}4.51\gain{19} & \rightedgecolor{cpdrow}{21.1} \\
 & Floodgates & 2.05 & 9.5 & 3.07 & 14.3 & 4.13 & 19.1 & 2.63 & 12.2 & 4.01 & 18.8 \\
 & \cellcolor{cpdrow}Floodgates \textit{\footnotesize w.}$\mathtt{{CPD}}$ & \cellcolor{cpdrow}3.58\gain{75} & \cellcolor{cpdrow}16.8 & \cellcolor{cpdrow}4.74\gain{54} & \cellcolor{cpdrow}22.6 & \cellcolor{cpdrow}5.14\gain{24} & \cellcolor{cpdrow}24.2 & \cellcolor{cpdrow}4.03\gain{53} & \cellcolor{cpdrow}19.0 & \cellcolor{cpdrow}4.90\gain{22} & \rightedgecolor{cpdrow}{23.3} \\
\midrule
\multicolumn{12}{c}{\boldmath $\mathtt{T=1.0}$, $\,\mathtt{p=0.9}$} \\
\midrule
\multirow{4}{*}{\rotatebox[origin=c]{90}{\shortstack{$\mathtt{Recurrent}$\\$\mathtt{Llama~3.2}$}}} & DAS-Wave & 1.64 & 6.5 & 2.20 & 8.8 & 2.53 & 10.0 & 2.21 & 8.8 & 3.58 & 14.4 \\
 & \cellcolor{cpdrow}DAS-Wave \textit{\footnotesize w.}$\mathtt{{CPD}}$ & \cellcolor{cpdrow}3.81\gain{133} & \cellcolor{cpdrow}16.7 & \cellcolor{cpdrow}4.34\gain{97} & \cellcolor{cpdrow}19.4 & \cellcolor{cpdrow}4.42\gain{74} & \cellcolor{cpdrow}19.4 & \cellcolor{cpdrow}4.13\gain{86} & \cellcolor{cpdrow}18.2 & \cellcolor{cpdrow}4.78\gain{34} & \rightedgecolor{cpdrow}{21.4} \\
 & Floodgates & 1.53 & 6.3 & 2.14 & 9.0 & 2.28 & 9.4 & 2.31 & 9.5 & 3.68 & 15.4 \\
 & \cellcolor{cpdrow}Floodgates \textit{\footnotesize w.}$\mathtt{{CPD}}$ & \cellcolor{cpdrow}3.98\gain{160} & \cellcolor{cpdrow}18.2 & \cellcolor{cpdrow}4.70\gain{119} & \cellcolor{cpdrow}21.8 & \cellcolor{cpdrow}4.61\gain{102} & \cellcolor{cpdrow}21.0 & \cellcolor{cpdrow}4.31\gain{86} & \cellcolor{cpdrow}19.7 & \cellcolor{cpdrow}5.29\gain{44} & \rightedgecolor{cpdrow}{24.5} \\
\midrule
\multirow{4}{*}{\rotatebox[origin=c]{90}{\shortstack{$\mathtt{Huginn}$\\$\mathtt{3.5B}$}}} & DAS-Wave & 1.36 & 6.2 & 2.01 & 9.2 & 3.01 & 13.7 & 1.93 & 8.8 & 2.98 & 13.8 \\
 & \cellcolor{cpdrow}DAS-Wave \textit{\footnotesize w.}$\mathtt{{CPD}}$ & \cellcolor{cpdrow}3.12\gain{130} & \cellcolor{cpdrow}14.5 & \cellcolor{cpdrow}3.78\gain{88} & \cellcolor{cpdrow}17.7 & \cellcolor{cpdrow}4.37\gain{45} & \cellcolor{cpdrow}20.3 & \cellcolor{cpdrow}3.64\gain{88} & \cellcolor{cpdrow}16.8 & \cellcolor{cpdrow}4.27\gain{43} & \rightedgecolor{cpdrow}{20.1} \\
 & Floodgates & 1.32 & 6.1 & 1.95 & 9.2 & 3.03 & 14.1 & 1.92 & 8.9 & 3.10 & 14.6 \\
 & \cellcolor{cpdrow}Floodgates \textit{\footnotesize w.}$\mathtt{{CPD}}$ & \cellcolor{cpdrow}3.19\gain{142} & \cellcolor{cpdrow}15.1 & \cellcolor{cpdrow}4.05\gain{107} & \cellcolor{cpdrow}19.3 & \cellcolor{cpdrow}4.78\gain{58} & \cellcolor{cpdrow}22.6 & \cellcolor{cpdrow}3.68\gain{92} & \cellcolor{cpdrow}17.4 & \cellcolor{cpdrow}4.55\gain{47} & \rightedgecolor{cpdrow}{21.8} \\
\bottomrule
\end{tabular}
}
\end{table*}

\subsection{Greedy Decoding and the Greedy--Sampling Gap}
\label{app:greedy}

CPD coincides with its underlying drafter under greedy
decoding (Table~\ref{tab:greedy}).
Under stochastic sampling, CPD recovers a substantial
fraction of the greedy--sampling gap across all matched settings (Table~\ref{tab:gap}).

\begin{table*}[htbp]
\caption{\textbf{Decoding performance under greedy decoding.}
DAS-Wave and Floodgates also represent their CPD counterparts.
$^\dagger$ denotes official implementations with their own
autoregressive references.
$\tau$ is not applicable to LoopSpec and LoopAhead, whose
pipelined decoding schemes do not perform block-level verification.
}
\label{tab:greedy}
\centering
\small
\setlength{\tabcolsep}{5pt}
\begin{tabular}{@{}l*{5}{cc}@{}}
\toprule
\multirow{2}{*}{\textbf{Method}} & \multicolumn{2}{c}{\textbf{GSM8K}} & \multicolumn{2}{c}{\textbf{MATH-500}} & \multicolumn{2}{c}{\textbf{HumanEval+}} & \multicolumn{2}{c}{\textbf{MBPP+}} & \multicolumn{2}{c}{\textbf{BBH}} \\
\cmidrule(lr){2-3}\cmidrule(lr){4-5}\cmidrule(lr){6-7}\cmidrule(lr){8-9}\cmidrule(l){10-11}
 & Speedup & $\tau$ & Speedup & $\tau$ & Speedup & $\tau$ & Speedup & $\tau$ & Speedup & $\tau$ \\
\midrule
\multicolumn{11}{c}{$\mathtt{Recurrent~Llama~3.2}$} \\
\midrule
DAS-Wave & 4.71 & 18.6 & 5.78 & 23.4 & 5.85 & 23.1 & 5.15 & 20.3 & 5.77 & 23.2 \\
Floodgates & 5.22 & 21.6 & 6.74 & 28.4 & 6.81 & 28.0 & 5.75 & 23.6 & 6.48 & 27.2 \\
\midrule
\multicolumn{11}{c}{$\mathtt{Recurrent~TinyLlama}$} \\
\midrule
DAS-Wave & 6.23 & 19.7 & 7.05 & 22.7 & 7.12 & 22.6 & 6.44 & 20.4 & 6.99 & 22.6 \\
Floodgates & 6.92 & 23.0 & 7.98 & 26.9 & 8.11 & 27.1 & 7.05 & 23.5 & 7.66 & 26.0 \\
\midrule
\multicolumn{11}{c}{{\fontfamily{cmtt}\selectfont Recurrent OLMo-2}} \\
\midrule
DAS-Wave & 5.36 & 20.3 & - & - & 6.04 & 22.9 & 6.06 & 22.9 & - & - \\
\midrule
\multicolumn{11}{c}{$\mathtt{Huginn~3.5B}$} \\
\midrule
DAS-Wave & 4.00 & 18.1 & 5.07 & 23.3 & 5.00 & 22.7 & 4.20 & 19.0 & 4.79 & 22.0 \\
Floodgates & 4.30 & 19.8 & 5.85 & 27.4 & 5.73 & 26.5 & 4.64 & 21.4 & 5.28 & 24.7 \\
\bottomrule
\end{tabular}
\end{table*}

\begin{table}[htbp]
\caption{\textbf{Recovery of the greedy--sampling gap.}
Gap denotes the decrease in $\tau$ from greedy decoding
to independent resampling ($T=1.0$, top-$p=0.7$).
Recovery denotes the percentage of this gap recovered by CPD,
computed as $(\tau_{\mathrm{CPD}}-\tau_{\mathrm{ind}})/
(\tau_{\mathrm{greedy}}-\tau_{\mathrm{ind}})$.
Values above 100\% indicate that CPD exceeds the greedy committed length.}
\label{tab:gap}
\centering
\small
\setlength{\tabcolsep}{5pt}
\begin{tabular}{@{}ll*{4}{c}@{}}
\toprule
\multirow{2}{*}{\textbf{Model}} & \multirow{2}{*}{\textbf{Benchmark}} & \multicolumn{2}{c}{\textbf{DAS-Wave}} & \multicolumn{2}{c}{\textbf{Floodgates}} \\
\cmidrule(lr){3-4}\cmidrule(l){5-6}
 & & Gap & Recovery (\%) & Gap & Recovery (\%) \\
\midrule
\multirow{5}{*}{$\mathtt{Recurrent~Llama~3.2}$} & GSM8K & 9.1 & 87 & 11.8 & 80 \\
 & MATH-500 & 9.7 & 79 & 13.5 & 70 \\
 & HumanEval+ & 7.7 & 75 & 9.9 & 71 \\
 & MBPP+ & 6.6 & 103 & 8.3 & 97 \\
 & BBH & 4.7 & 85 & 6.7 & 85 \\
\midrule
\multirow{5}{*}{$\mathtt{Recurrent~TinyLlama}$} & GSM8K & 9.8 & 83 & 12.6 & 77 \\
 & MATH-500 & 9.3 & 80 & 12.9 & 80 \\
 & HumanEval+ & 7.4 & 73 & 9.9 & 69 \\
 & MBPP+ & 7.3 & 82 & 9.2 & 82 \\
 & BBH & 5.2 & 83 & 6.6 & 79 \\
\midrule
\multirow{3}{*}{{\fontfamily{cmtt}\selectfont Recurrent OLMo-2}} & GSM8K & 9.9 & 85 & - & - \\
 & HumanEval+ & 7.3 & 83 & - & - \\
 & MBPP+ & 8.1 & 78 & - & - \\
\midrule
\multirow{5}{*}{$\mathtt{Huginn~3.5B}$} & GSM8K & 8.6 & 75 & 10.2 & 73 \\
 & MATH-500 & 8.8 & 67 & 11.3 & 63 \\
 & HumanEval+ & 5.2 & 72 & 6.7 & 62 \\
 & MBPP+ & 6.4 & 70 & 9.5 & 73 \\
 & BBH & 4.2 & 82 & 5.7 & 77 \\
\bottomrule
\end{tabular}
\end{table}

\subsection{Block Verification}
\label{app:bv-results}

CPD preserves distributional exactness under block verification~\citep{sun2025block} (Theorem~\ref{thm:exact}; Appendix~\ref{app:bv}).
As shown in Table~\ref{tab:bv}, CPD consistently improves throughput for both DAS-Wave and Floodgates across all evaluated models and benchmarks.

\begin{table*}[htbp]
\caption{\textbf{Decoding performance of CPD under block verification} (temperature~1.0, top-$p$~0.7).
Percentages denote throughput gains over the corresponding drafters without CPD on the same problems. BBH uses every eighth problem (814 problems)
}
\label{tab:bv}
\centering
\setlength{\tabcolsep}{4pt}
\resizebox{0.9\textwidth}{!}{%
\begin{tabular}{@{}l*{5}{cc}@{}}
\toprule
\multirow{2}{*}{\textbf{Method}} & \multicolumn{2}{c}{\textbf{GSM8K}} & \multicolumn{2}{c}{\textbf{MATH-500}} & \multicolumn{2}{c}{\textbf{HumanEval+}} & \multicolumn{2}{c}{\textbf{MBPP+}} & \multicolumn{2}{c}{\textbf{BBH}} \\
\cmidrule(lr){2-3}\cmidrule(lr){4-5}\cmidrule(lr){6-7}\cmidrule(lr){8-9}\cmidrule(l){10-11}
 & Speedup & $\tau$ & Speedup & $\tau$ & Speedup & $\tau$ & Speedup & $\tau$ & Speedup & $\tau$ \\
\midrule
\multicolumn{11}{c}{$\mathtt{Recurrent~Llama~3.2}$} \\
\midrule
DAS-Wave \textit{\footnotesize w.}$\mathtt{{CPD}}$ & 3.97\gain{64} & 17.5 & 4.79\gain{40} & 21.5 & 4.83\gain{24} & 21.3 & 4.66\gain{34} & 20.6 & 5.04\gain{10} & 22.5 \\
Floodgates \textit{\footnotesize w.}$\mathtt{{CPD}}$ & 4.27\gain{80} & 19.4 & 5.41\gain{52} & 24.9 & 5.56\gain{26} & 25.3 & 5.12\gain{38} & 23.3 & 5.67\gain{16} & 26.1 \\
\midrule
\multicolumn{11}{c}{$\mathtt{Recurrent~TinyLlama}$} \\
\midrule
DAS-Wave \textit{\footnotesize w.}$\mathtt{{CPD}}$ & 5.40\gain{70} & 18.2 & 6.22\gain{48} & 21.3 & 5.99\gain{23} & 20.2 & 5.70\gain{37} & 19.2 & 6.31\gain{17} & 21.7 \\
Floodgates \textit{\footnotesize w.}$\mathtt{{CPD}}$ & 5.78\gain{82} & 20.5 & 6.87\gain{64} & 24.6 & 6.91\gain{33} & 24.5 & 6.30\gain{45} & 22.4 & 6.91\gain{20} & 24.9 \\
\midrule
\multicolumn{11}{c}{{\fontfamily{cmtt}\selectfont Recurrent OLMo-2}} \\
\midrule
DAS-Wave \textit{\footnotesize w.}$\mathtt{{CPD}}$ & 4.63\gain{69} & 19.2 & - & - & 5.23\gain{26} & 21.5 & 5.18\gain{31} & 21.4 & - & - \\
\midrule
\multicolumn{11}{c}{$\mathtt{Huginn~3.5B}$} \\
\midrule
DAS-Wave \textit{\footnotesize w.}$\mathtt{{CPD}}$ & 3.47\gain{67} & 16.2 & 4.45\gain{39} & 20.7 & 4.60\gain{19} & 21.3 & 3.80\gain{36} & 17.5 & 4.53\gain{17} & 21.3 \\
Floodgates \textit{\footnotesize w.}$\mathtt{{CPD}}$ & 3.68\gain{76} & 17.3 & 4.95\gain{42} & 23.4 & 5.13\gain{19} & 24.2 & 4.02\gain{56} & 18.9 & 4.89\gain{21} & 23.4 \\
\bottomrule
\end{tabular}
}
\end{table*}

\subsection{Same-Engine Comparison with LoopSpec}
\label{app:loopspec-engine}

To control for implementation differences, we port LoopSpec to the Floodgates inference engine with proposal depths $(2,8)$, extending its evaluation to Huginn~3.5B beyond the models supported by the official implementation.
Table~\ref{tab:loopspec-engine} reports speedups relative to the same autoregressive references as Table~\ref{tab:main}.

\begin{table*}[h]
\caption{\textbf{LoopSpec in the shared inference engine.}
Results use proposal depths $(2,8)$ at temperature~1.0
and top-$p$~0.7, with the same autoregressive references as Table~\ref{tab:main}.
$\gamma$ denotes the mean accepted length of LoopSpec,
measured in tokens generated per $R$ recurrent
steps~\citep{cho2026loopspec}.}
\label{tab:loopspec-engine}
\centering
\setlength{\tabcolsep}{4pt}
\resizebox{0.85\textwidth}{!}{%
\begin{tabular}{@{}l*{5}{cc}@{}}
\toprule
\multirow{2}{*}{\textbf{Model}} & \multicolumn{2}{c}{\textbf{GSM8K}} & \multicolumn{2}{c}{\textbf{MATH-500}} & \multicolumn{2}{c}{\textbf{HumanEval+}} & \multicolumn{2}{c}{\textbf{MBPP+}} & \multicolumn{2}{c}{\textbf{BBH}} \\
\cmidrule(lr){2-3}\cmidrule(lr){4-5}\cmidrule(lr){6-7}\cmidrule(lr){8-9}\cmidrule(l){10-11}
 & Speedup & $\gamma$ & Speedup & $\gamma$ & Speedup & $\gamma$ & Speedup & $\gamma$ & Speedup & $\gamma$ \\
\midrule
$\mathtt{Recurrent~Llama~3.2}$ & 3.95 & 12.2 & 4.80 & 13.7 & 5.16 & 14.0 & 4.98 & 13.7 & 4.81 & 13.8 \\
$\mathtt{Recurrent~TinyLlama}$ & 4.89 & 12.3 & 5.71 & 13.4 & 6.12 & 14.0 & 5.64 & 13.4 & 5.89 & 13.6 \\
$\mathtt{Huginn~3.5B}$ & 1.59 & 4.7 & 2.09 & 7.3 & 2.93 & 8.0 & 2.72 & 7.1 & 1.48 & 6.3 \\
\bottomrule
\end{tabular}
}
\end{table*}

\begin{table*}[h]
\caption{\textbf{Absolute decoding throughput across implementations.}
Throughput is reported in tokens/s ($T=1.0$, top-$p=0.7$).
Each implementation uses its own autoregressive reference
for the speedups in Tables~\ref{tab:main} and~\ref{tab:main-olmo}.
$^\dagger$ denotes official implementations.
Evaluation coverage and timing protocols are detailed in Appendix~\ref{app:exp-methods} and~\ref{app:exp-measurement}.}
\label{tab:abs-throughput}
\centering
\setlength{\tabcolsep}{4pt}
\resizebox{0.75\textwidth}{!}{%
\begin{tabular}{@{}cll*{5}{c}@{}}
\toprule
\textbf{Model} & \textbf{Implementation} & \textbf{Method} & \textbf{GSM8K} & \textbf{MATH-500} & \textbf{HumanEval+} & \textbf{MBPP+} & \textbf{BBH} \\
\midrule
\multicolumn{8}{c}{\boldmath $\mathtt{T=1.0}$, $\,\mathtt{p=0.7}$} \\
\midrule
\multirow{9}{*}{\rotatebox[origin=c]{90}{\shortstack{$\mathtt{Recurrent}$\\$\mathtt{Llama~3.2}$}}} & \multirow{5}{*}{Shared engine} & Autoregressive & 44.2 & 43.3 & 44.0 & 44.3 & 43.3 \\
&  & LoopSpec & 174.4 & 207.9 & 227.2 & 220.9 & 208.2 \\
 &  & DAS-Wave & 107.0 & 148.0 & 171.3 & 154.0 & 198.4 \\
 &  & \cellcolor{cpdrow}DAS-Wave \textit{\footnotesize w.}$\mathtt{{CPD}}$ & \cellcolor{cpdrow}175.1 & \cellcolor{cpdrow}206.1 & \cellcolor{cpdrow}211.9 & \cellcolor{cpdrow}205.8 & \rightedgecolor{cpdrow}{217.4} \\
 &  & Floodgates & 104.8 & 154.1 & 193.6 & 165.1 & 212.8 \\
 &  & \cellcolor{cpdrow}Floodgates \textit{\footnotesize w.}$\mathtt{{CPD}}$ & \cellcolor{cpdrow}186.7 & \cellcolor{cpdrow}227.6 & \cellcolor{cpdrow}242.4 & \cellcolor{cpdrow}227.3 & \rightedgecolor{cpdrow}{244.8} \\
\cmidrule(l){2-8}
 & \multirow{2}{*}{SGLang$^\dagger$} & Autoregressive & 37.6 & 35.5 & 37.4 & 37.6 & 36.1 \\
 &  & LoopSpec & 144.2 & 178.1 & 188.4 & 180.0 & 175.4 \\
\cmidrule(l){2-8}
 & \multirow{2}{*}{LoopAhead$^\dagger$} & Autoregressive & 39.0 & 38.3 & 38.9 & 38.9 & 38.3 \\
 &  & LoopAhead & 124.9 & 138.8 & 145.2 & 147.8 & 154.2 \\
\midrule
\multirow{9}{*}{\rotatebox[origin=c]{90}{\shortstack{$\mathtt{Recurrent}$\\$\mathtt{TinyLlama}$}}} & \multirow{5}{*}{Shared engine} & Autoregressive & 42.5 & 41.8 & 42.3 & 42.8 & 41.6 \\
&  & LoopSpec & 208.0 & 238.5 & 258.8 & 241.5 & 245.3 \\
 &  & DAS-Wave & 134.5 & 175.4 & 205.6 & 178.4 & 226.5 \\
 &  & \cellcolor{cpdrow}DAS-Wave \textit{\footnotesize w.}$\mathtt{{CPD}}$ & \cellcolor{cpdrow}227.8 & \cellcolor{cpdrow}254.4 & \cellcolor{cpdrow}258.5 & \cellcolor{cpdrow}242.2 & \rightedgecolor{cpdrow}{261.3} \\
 &  & Floodgates & 134.7 & 175.0 & 219.3 & 186.2 & 238.3 \\
 &  & \cellcolor{cpdrow}Floodgates \textit{\footnotesize w.}$\mathtt{{CPD}}$ & \cellcolor{cpdrow}242.1 & \cellcolor{cpdrow}284.0 & \cellcolor{cpdrow}287.5 & \cellcolor{cpdrow}264.4 & \rightedgecolor{cpdrow}{286.0} \\
\cmidrule(l){2-8}
 & \multirow{2}{*}{SGLang$^\dagger$} & Autoregressive & 35.0 & 33.5 & 34.8 & 35.2 & 33.3 \\
 &  & LoopSpec & 181.2 & 204.0 & 224.3 & 217.8 & 208.7 \\
\cmidrule(l){2-8}
 & \multirow{2}{*}{LoopAhead$^\dagger$} & Autoregressive & 36.7 & 36.2 & 36.8 & 36.7 & 36.0 \\
 &  & LoopAhead & 126.9 & 134.2 & 174.3 & 154.0 & 149.1 \\
\midrule
\multirow{5}{*}{\rotatebox[origin=c]{90}{\shortstack{$\mathtt{Huginn}$\\$\mathtt{3.5B}$}}} & \multirow{5}{*}{Shared engine} & Autoregressive & 14.5 & 14.2 & 14.5 & 14.6 & 14.2 \\
&  & LoopSpec & 23.0 & 29.5 & 42.4 & 39.6 & 21.0 \\
 &  & DAS-Wave & 30.2 & 45.1 & 55.8 & 40.6 & 54.0 \\
 &  & \cellcolor{cpdrow}DAS-Wave \textit{\footnotesize w.}$\mathtt{{CPD}}$ & \cellcolor{cpdrow}49.6 & \cellcolor{cpdrow}62.1 & \cellcolor{cpdrow}66.4 & \cellcolor{cpdrow}54.0 & \rightedgecolor{cpdrow}{63.5} \\
 &  & Floodgates & 30.1 & 49.2 & 62.1 & 37.6 & 57.2 \\
 &  & \cellcolor{cpdrow}Floodgates \textit{\footnotesize w.}$\mathtt{{CPD}}$ & \cellcolor{cpdrow}52.3 & \cellcolor{cpdrow}69.5 & \cellcolor{cpdrow}73.7 & \cellcolor{cpdrow}58.4 & \rightedgecolor{cpdrow}{69.0} \\
\midrule
\multirow{7}{*}{\rotatebox[origin=c]{90}{\shortstack{$\mathtt{Recurrent}$\\{\fontfamily{cmtt}\selectfont OLMo-2}}}} & \multirow{3}{*}{Shared engine} & Autoregressive & 41.2 & -- & 40.9 & 41.2 & -- \\
 &  & DAS-Wave & 112.8 & -- & 169.4 & 162.8 & -- \\
 &  & \cellcolor{cpdrow}DAS-Wave \textit{\footnotesize w.}$\mathtt{{CPD}}$ & \cellcolor{cpdrow}188.3 & \cellcolor{cpdrow}-- & \cellcolor{cpdrow}215.6 & \cellcolor{cpdrow}212.0 & \rightedgecolor{cpdrow}{--} \\
\cmidrule(l){2-8}
 & \multirow{2}{*}{SGLang$^\dagger$} & Autoregressive & 26.6 & -- & 26.4 & 26.6 & -- \\
 &  & LoopSpec & 112.2 & -- & 129.9 & 135.4 & -- \\
\cmidrule(l){2-8}
 & \multirow{2}{*}{LoopAhead$^\dagger$} & Autoregressive & 33.0 & -- & 33.0 & 32.7 & -- \\
 &  & LoopAhead & 120.9 & -- & 137.9 & 146.6 & -- \\
\bottomrule
\end{tabular}
}
\end{table*}




\end{document}